\pdfoutput=1
\documentclass[journal]{IEEEtran}
\usepackage{cite}
\usepackage{amsmath,amssymb,amsfonts}
\usepackage{graphicx}
\usepackage[table]{xcolor}
\usepackage{textcomp}
\usepackage{stfloats}
\usepackage{makecell}
\usepackage{tabularx,array,multirow,booktabs,rotating}
\usepackage[ruled]{algorithm2e}
\usepackage{tikz}
\usetikzlibrary{positioning, fit, backgrounds, arrows.meta, shapes.geometric, calc, decorations.pathreplacing}

\usepackage{enumitem}
\setitemize[0]{leftmargin=*}

\usepackage[font=footnotesize,labelsep=period]{caption}
\usepackage[font=footnotesize]{subcaption}
\usepackage[colorlinks=true,allcolors=blue,bookmarksnumbered=true]{hyperref}

\SetKwInOut{KwInput}{Input}
\SetKwInOut{KwOutput}{Output}
\SetKwInOut{KwHyper}{Hyperparameters}

\begin{document}

\title{GRC-DM: Geometry-Robust Conflict-Aware Decision-Making for Unsignalized Intersections}

\author{Ashraful Alam Khan\textsuperscript{1}, Ibrahima Mamoudou\textsuperscript{1}, Shahriar Hasan\textsuperscript{2},\\
Md Azam Hossain\textsuperscript{1}, and Abu Raihan Mostofa Kamal\textsuperscript{1}\\[0.8ex]
{\normalsize \textsuperscript{1}Department of Computer Science and Engineering, Islamic University of Technology, Gazipur 1704, Bangladesh\\
\textsuperscript{2}Department of Computer Science and Engineering, M\"{a}lardalen University, 721 23 V\"{a}ster\aa{}s, Sweden}%
\thanks{Corresponding author: Shahriar Hasan (e-mail: shahriar.hasan@mdu.se).}}

\markboth{Preprint}{Khan \MakeLowercase{\textit{et al.}}: Geometry-Robust Conflict-Aware Decision-Making}

\maketitle

\begin{abstract}
Deep reinforcement learning policies for connected and automated vehicles navigating unsignalized intersections often transfer poorly to unseen geometries. One reason is that they learn to map a state to an action, and states based on Cartesian vehicle positions can change with the intersection layout. Moreover, when the states of the surrounding vehicles are concatenated, listing the same vehicles in a different order can change the decision. To address both problems, this paper proposes Geometry-Robust Conflict-Aware Decision-Making (GRC-DM), a single-agent framework with a three-stage state representation. First, each potential conflict is described by the Frenet (path-based) distances of the ego vehicle and a neighbor to their shared conflict point, their velocities, and their movement intentions. The most relevant neighbors are then selected and aggregated through ego-conditioned cross-attention into a permutation-invariant state. To test the generalization, the policy is trained in simulation on one orthogonal, single-lane four-way intersection and evaluated zero-shot on five unseen geometries under six traffic-demand scenarios. GRC-DM achieves the lowest collision rate of all compared policies on every unseen geometry, with a mean (0.28\%) close to that on the training geometry (0.33\%). In contrast, with Cartesian positions instead of Frenet distances, the collision rate rises from 0.17\% on the training geometry to 5.42\% on the unseen ones. However, the safety of GRC-DM comes at the cost of efficiency, with 12.9\% timeouts on the unseen geometries. These results indicate that, for this intersection class, generalization can be achieved through the state representation, without training on multiple geometries.
\end{abstract}


\section{Introduction}
\label{sec:introduction}
\IEEEPARstart{R}{oad} intersections remain among the most safety-critical elements of road transportation, accounting for approximately 19\% of all road fatalities in the European Union (EU) in 2024 \cite{EC_RoadSafety_2026}. Signalized intersections assign right-of-way predictably but can be inefficient under high traffic demand \cite{Ashkan2022Survey}, whereas at unsignalized intersections governed by stop signs or yield rules, crossing decisions depend on human drivers' perception and judgment. 
This reliance is a major safety concern, as studies indicate that human error plays a role in approximately 95\% of road traffic accidents in the EU \cite{EC_GSR_2022}.

Connected and automated vehicles (CAVs) can mitigate this risk by sharing their states and intended routes beyond the range of onboard sensors. With this information, an ego vehicle can decide whether to yield to or proceed ahead of conflicting vehicles by adjusting its longitudinal acceleration. This work focuses on such vehicle-level decision-making, rather than on intersection-level schemes that coordinate all vehicles through reservation or optimization \cite{dresner2004multiagent, Fayazi2018}. Rule-based methods using time-to-collision (TTC) are common for this task. However, they assume constant velocities, tend to be overly cautious, and require handcrafted rules for an increasing number of scenarios \cite{isele2018navigating}. Deep reinforcement learning (DRL) addresses these limitations by learning crossing policies directly from interaction with the traffic environment \cite{isele2018navigating, kai2020multi}. However, the effectiveness of DRL depends largely on how the surrounding traffic is represented in the agent's state.

In DRL-based decision-making for an ego vehicle at intersections, vector-based state representations are widely used. These approaches typically describe the ego and neighboring vehicles by vectors of kinematic attributes such as position, speed, and heading, with positions expressed in Cartesian coordinates, either in a global frame or relative to the ego vehicle \cite{kai2020multi, li2024decision, xiao2024decision, shu2021driving}. However, Cartesian coordinates describe where vehicles are located in space, which ties such position-based states to the intersection layout.
A change in intersection orientation alters global Cartesian states, while a change in crossing angle alters the relative positions of conflicting vehicles even in an ego-relative frame. Consequently, two interactions with identical distances to their crossing point and identical speeds can produce different state values, creating a distribution shift between training and deployment. Accordingly, DRL policies trained on one intersection have been shown to transfer poorly to other intersection types \cite{Isele2017Transferring}, and policies relying on precomputed position-based features have been shown to collapse on an unseen geometry \cite{Schier2023Deep}.

Alternative abstractions have been proposed to reduce this sensitivity. They represent the traffic by the predicted occupancy of the ego vehicle's path~\cite{Kurzer2021Generalizing}, by aggregate statistics of traffic streams~\cite{wang2025learning}, or by graphs of road segments and vehicles~\cite{Schier2023Deep, Klimke2022EnhancedGraph}. However, they assume constant velocities, discard individual vehicle states, or keep the road topology in the input, respectively.

Closest to this work, Kamran et al.~\cite{kamran2020risk} describe each relevant vehicle by its velocity and by the distances of this vehicle and the ego vehicle to their conflict zone. However, their policy selects among three high-level actions, concatenates the vehicle features, and is evaluated at a single intersection. It therefore remains open whether a conflict-relative representation allows a policy trained on one geometry to control a vehicle safely on unseen geometries.

This work addresses this question. It builds on Frenet coordinates (Appendix~\ref{app:preliminaries_frenet_space}), which measure a vehicle's position by the arc length it has traveled along its own reference path rather than by its location in a fixed global frame. These coordinates are used to relate each pair of vehicles directly by the distances that each must still travel along its own path to their shared conflict point.
Accordingly, each potential interaction is described by these longitudinal Frenet distances, together with the vehicles' longitudinal velocities and movement intentions. Each component is unaffected by how the intersection is oriented: path distances and velocities are scalars measured along each route, and movement intentions are labels of the route itself.
Hence, rotating the intersection leaves the proposed state unchanged. A change in crossing angle affects it only through these distances: if the new angle lengthens a vehicle's path to the conflict point, its Frenet distance increases by the same amount, because the vehicle must actually travel farther and will arrive later. The state therefore reflects how far each vehicle must travel rather than where it is located. In contrast, Cartesian position-based states can change with the layout even when the interaction remains the same.

In addition to geometry dependence, the state representation must handle a varying number of surrounding vehicles that have no natural order. Many methods concatenate the vehicle states into the input of a multilayer perceptron (MLP)~\cite{kai2020multi, zheng2022, shu2021driving, yan2021courteous} or feed them sequentially into a recurrent network~\cite{antonio2022multi}, so the output can depend on the input order. Sorting the vehicles, for example by distance~\cite{yan2021courteous, antonio2022multi, xiao2024decision}, does not solve this problem, because a small physical change can swap two vehicles and thus change the input abruptly. Set-based~\cite{zaheer2017deep, huegle2019dynamic} and graph-based~\cite{Schier2023Deep, Klimke2022EnhancedGraph} representations avoid it through order-independent aggregation. Attention mechanisms also model interactions among traffic participants~\cite{li2024decision, liu2025cooperative, Seong2021, Xue2022}, but they are permutation invariant only if the vehicles are encoded without order-specific inputs and aggregated symmetrically~\cite{zaheer2017deep}.

Taken together, a learning-based decision-making framework intended to operate across varying intersection geometries must satisfy two complementary requirements. First, its state representation should reduce dependence on the intersection layout, so that equivalent interactions yield comparable states across geometries. Second, it should be invariant to the ordering of neighboring vehicles, so that the learned policy does not depend on how they are arranged in the input.

To this end, we propose \emph{Geometry-Robust Conflict-Aware Decision-Making (GRC-DM)}, a single-agent DRL framework that addresses both requirements for a CAV at unsignalized intersections through a three-stage state representation. The conflict-relative description introduced above forms the \emph{Geometry-Relaxed State}, which reduces the dependence on the intersection layout. This state is then narrowed down to the most relevant neighbors and aggregated by an attention mechanism into a permutation-invariant \emph{Interaction State}, from which the policy determines the longitudinal acceleration of the ego vehicle. The main contributions of this article are summarized as follows:

\begin{itemize}[leftmargin=*, topsep=2pt, itemsep=1pt, parsep=0pt, partopsep=0pt]
\item A \emph{Geometry-Relaxed State} that describes each potential conflict by the Frenet distances of the ego vehicle and the neighbor to their shared conflict point, together with their velocities and movement intentions, instead of Cartesian positions. This reduces the dependence on the intersection layout in the state itself, so that it does not have to be learned from many geometries.

\item An \emph{Interaction State} that aggregates a compact set of prioritized neighbors through ego-conditioned multi-head cross-attention. The policy thus learns how strongly each neighbor should influence the decision, which substantially improves collision avoidance, and its decision is, by design, invariant to the ordering of these neighbors.

\item A \emph{systematic evaluation} of the zero-shot generalization to unseen geometries and the robustness to neighbor ordering, in comparison with ablation variants and benchmarks derived from published learning-based methods. GRC-DM achieves the lowest collision rate of all compared policies on every unseen geometry, with a mean close to that on the training geometry, and its decisions are unaffected by the order of the neighbors.

\end{itemize}

The remainder of this paper is organized as follows. Section~\ref{sec:related_work} reviews the related work, and Section~\ref{sec:problem_formulation} presents the problem formulation and an overview of the proposed GRC-DM framework. Section~\ref{sec:state_representation} then describes the three-stage state representation, comprising the Geometry-Relaxed State, the Conflict-Relevant State, and the Interaction State. Section~\ref{sec:ppo_decision_making} presents the PPO-based decision-making, including the policy network, action space, and reward function. Section~\ref{sec:experimental_setup} describes the simulation environment, the evaluated methods, and the training and evaluation procedure, and Section~\ref{sec:results_and_discussion} presents the results. Finally, Section~\ref{sec:conclusion} concludes the paper and discusses its limitations.

\section{Related Work}
\label{sec:related_work}

\subsection{Decision-Making at Unsignalized Intersections}
\label{sec:rw_decision}
Crossing an unsignalized intersection requires a sequence of decisions under uncertainty about the behavior of surrounding vehicles. Rule-based methods commonly rely on time-to-collision (TTC): the ego vehicle proceeds only if each conflicting vehicle needs longer than a threshold to reach the crossing point, and otherwise yields~\cite{cosgun2017towards}. Such rules are interpretable but assume constant velocities, tend to be overly cautious, and require handcrafted rules for an increasing number of scenarios~\cite{isele2018navigating}. DRL instead learns a decision policy directly from interaction with the traffic environment and has been shown to outperform TTC rules in task completion time and success rate~\cite{isele2018navigating}; it has since been widely applied to unsignalized intersections in single-agent~\cite{kai2020multi, shu2021driving, li2024decision, xiao2024decision} and multi-agent formulations~\cite{zheng2022, antonio2022multi, zhang2024vn, yan2021courteous, liu2025cooperative}.

\subsection{State Representations and Geometry Generalization}
\label{sec:rw_state}
Most DRL methods adopt compact vector-based states, in which each vehicle is described by kinematic attributes such as position, speed, and heading, with positions in Cartesian coordinates, either in a global frame or relative to the ego vehicle~\cite{kai2020multi, li2024decision, xiao2024decision, shu2021driving, zheng2022, liu2025cooperative, antonio2022multi}. For instance, the multi-task DQN (MT-DQN) of Kai et al.~\cite{kai2020multi} describes the five nearest vehicles by their Cartesian positions, speeds, and headings relative to the ego vehicle, whereas the dueling deep Q-learning method (Dueling DQL) of Shu et al.~\cite{shu2021driving} describes each observed vehicle by its position and velocity along the fixed horizontal and vertical axes of the intersection. Because such positions are tied to the intersection layout, they limit transfer across geometries: policies relying on precomputed relative position features collapse on an unseen road geometry~\cite{Schier2023Deep}, and, similarly, a DQN that observes vehicles on a Cartesian grid transfers poorly to other intersection types~\cite{Isele2017Transferring}.

Several abstractions reduce this dependence. Kurzer et al.~\cite{Kurzer2021Generalizing} use Frenet coordinates to divide the ego vehicle's path into fixed-length patches that store when other traffic will occupy and vacate each patch, and train a DQN on this invariant environment representation (IER-DQN). This grid generalizes to unseen layouts, but its arrival times are predicted under a constant-velocity assumption, which fails when vehicles brake, yield, or start from rest, and the underlying distances and speeds are not available to the policy. In addition, vehicles on the same path are merged when their time gap is small, and each crossing path is encoded at a single patch, so closely following vehicles are no longer represented individually. Wang et al.~\cite{wang2025learning} use aggregate statistics of predefined traffic streams, such as queue length and waiting time, which discard individual vehicle states and support only a binary stop-or-go decision. Kamran et al.~\cite{kamran2020risk} use the distances of the ego vehicle and other vehicles to their conflict zones, together with their velocities, to learn high-level discrete decisions at occluded intersections. Their evaluation focuses on a single intersection, which leaves the generalization to other geometries open. Graph-based methods~\cite{Schier2023Deep, Klimke2022EnhancedGraph} encode road segments and vehicles as nodes and generalize to unseen geometries; however, since the road topology remains part of the input, a different intersection layout yields a different graph, so geometric invariance must be learned from the training data rather than being built into the state representation.

\subsection{Representing Multiple Vehicles}
\label{sec:rw_multiple}
To handle multiple surrounding vehicles, many methods concatenate a fixed number of vehicle states into an ordered vector for an MLP, as in MT-DQN~\cite{kai2020multi}, Dueling DQL~\cite{shu2021driving}, and~\cite{zheng2022, yan2021courteous}, or feed them sequentially into a recurrent network~\cite{antonio2022multi}. In both cases, the output can depend on the input order, and sorting vehicles, for example by distance~\cite{yan2021courteous, antonio2022multi, xiao2024decision}, causes abrupt input changes when vehicles swap ranks. Deep Sets~\cite{zaheer2017deep, huegle2019dynamic} avoid this by encoding each vehicle with a shared network and aggregating the encodings symmetrically; graph-based methods achieve the same through message passing~\cite{Schier2023Deep, Klimke2022EnhancedGraph}. Attention is also widely used~\cite{li2024decision, liu2025cooperative, Seong2021, Xue2022}. However, it is permutation-invariant only if no order-specific inputs, such as positional encodings, are used and the vehicles are aggregated symmetrically~\cite{lee2019set}.

\subsection{Research Gap}
\label{sec:rw_gap}
Most reviewed methods, including the attention-based ones~\cite{li2024decision, xiao2024decision, liu2025cooperative}, rely on Cartesian positions and are therefore tied to the intersection layout. The abstractions that reduce this dependence discard individual vehicle information or keep the road topology in the input. Conflict-relative distances avoid these drawbacks~\cite{kamran2020risk}, but they have been combined with a concatenated input, whose output can depend on the vehicle order, and their generalization to unseen geometries has not been evaluated. GRC-DM addresses these gaps by describing each conflict by the Frenet distances that the ego vehicle and the conflicting vehicle must still travel to their shared conflict point, together with the velocities and movement intentions of both vehicles, and by processing these states with an ego-conditioned, permutation-invariant attention.

\section{Problem Formulation and GRC-DM Overview}\label{sec:problem_formulation}
This section first presents the considered intersection scenario, control zone, and underlying system assumptions. The resulting sequential decision-making problem is then formulated as a Markov Decision Process (MDP), followed by an overview of the proposed GRC-DM framework and its main processing stages.

\subsection{System Model and Assumptions}
\label{sec:system_model}

\begin{figure}
    \centering
    \includegraphics[width=\linewidth]{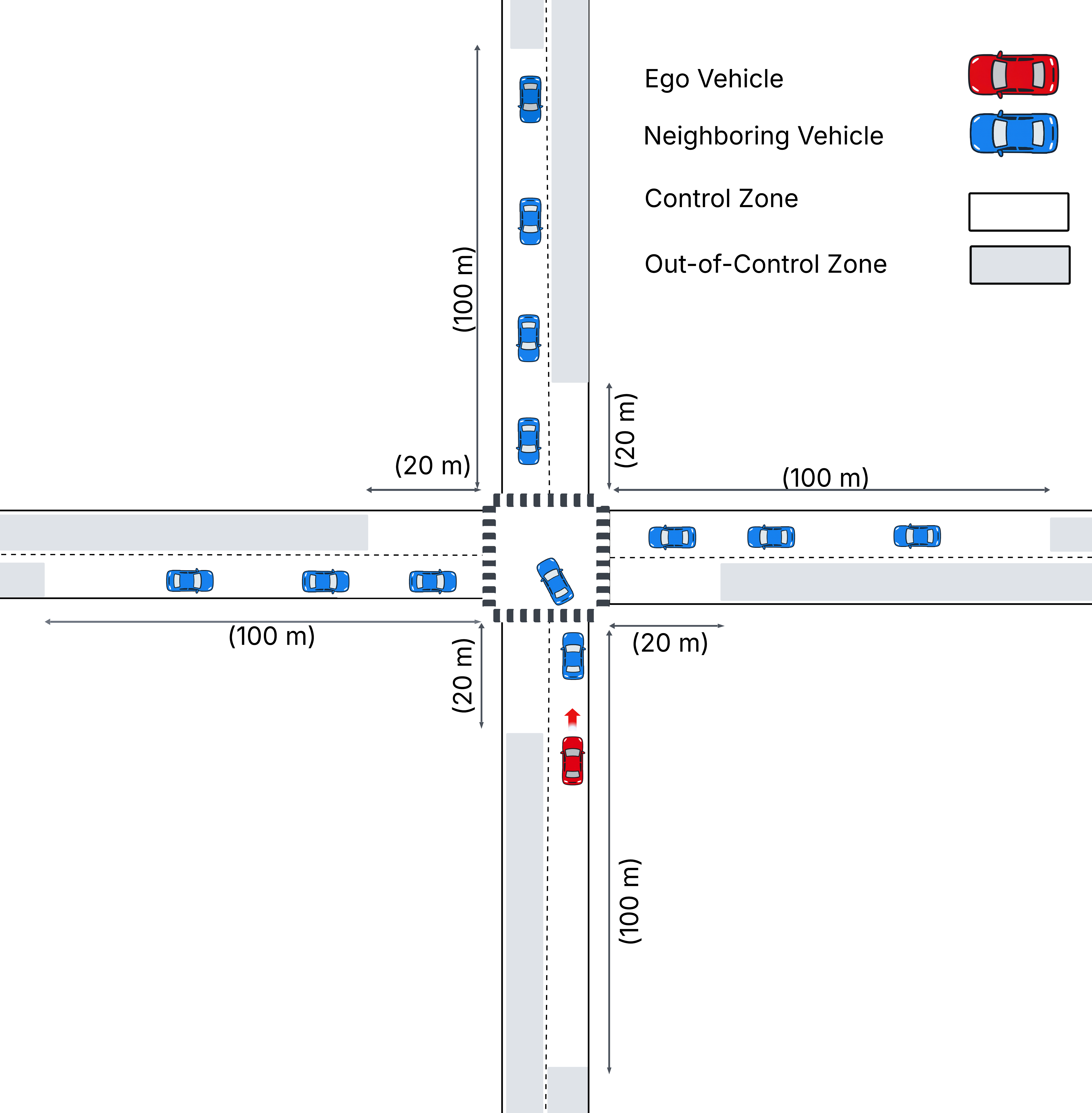}
    \caption{Single-lane four-way unsignalized intersection showing the
control zone (white) and out-of-control zones (gray) considered in the
proposed GRC-DM framework.}
\label{fig:control_zone}
\end{figure}

Fig.~\ref{fig:control_zone} shows the considered single-lane, four-way unsignalized intersection. The \emph{control zone} comprises the entire intersection area, a $100$~m segment of each approach lane preceding the intersection entry, and a $20$~m segment of each departure lane following the intersection exit. Within this zone, the ego vehicle follows its reference path, and its longitudinal acceleration is selected by the decision-making policy to cross the intersection safely and efficiently while accounting for interactions with surrounding traffic.

All vehicles in the control zone are assumed to be CAVs that share their current positions, velocities, and intended routes through vehicle-to-vehicle communication. These routes determine the reference paths and the potential conflict points used to construct the state. Beyond this shared information, the future motion of the surrounding vehicles is unknown to the ego vehicle. The communication is used only to exchange information, not to coordinate the crossing, and the surrounding vehicles do not yield to the ego vehicle. This conservative assumption is deliberate. It makes the ego vehicle alone responsible for resolving its conflicts at the intersection, so that its policy cannot rely on other vehicles to yield.

At each decision step $t$, the ego vehicle observes the current traffic state and selects a longitudinal acceleration $a_t$, after which the environment evolves to the next state. This sequential decision problem is formulated as an MDP, with the observed traffic state treated as the system state, and is represented by the tuple $(\mathcal{S},\mathcal{A},\mathcal{P},\mathcal{R},\gamma)$, where:
\begin{itemize}[leftmargin=*, topsep=2pt, itemsep=1pt, parsep=0pt, partopsep=0pt]
\item $\mathcal{S}$ is the set of traffic states observed by the ego vehicle;
\item $\mathcal{A}$ is the set of longitudinal control actions;
\item $\mathcal{P}: \mathcal{S}\times\mathcal{A}\times\mathcal{S}\rightarrow[0,1]$ is the probability of transitioning from $s_t$ to $s_{t+1}$ under action $a_t$;
\item $\mathcal{R}: \mathcal{S}\times\mathcal{A}\rightarrow\mathbb{R}$ is the reward function, which evaluates the outcome of action $a_t$ in state $s_t$;
\item $\gamma\in[0,1)$ is the discount factor, which weights future rewards.
\end{itemize}

Since the transition dynamics are not explicitly available, a model-free, single-agent deep reinforcement learning (DRL) framework is employed~\cite{sutton2018reinforcement,mnih2015humanlevel}. Its objective is to learn an optimal policy $\pi^{*}$ that maximizes the expected cumulative discounted return over an episode,
\begin{equation}
\pi^{*} = \arg\max_{\pi} \mathbb{E}_{\pi}\left[\sum_{t=0}^{T} \gamma^{t} r_t\right],
\label{eq:rl_objective}
\end{equation}
where $r_t$ is the reward at decision step $t$ and $T$ is the terminal step of the episode. GRC-DM approximates this policy using proximal policy optimization (PPO)~\cite{ppo}. The state representation is detailed in Section~\ref{sec:state_representation}, and the action space and reward function in Section~\ref{sec:ppo_decision_making}.

It is important to note that the proposed GRC-DM framework and its subsequent evaluation are based on the system assumptions discussed above, as well as on reliable communication of CAV information and the availability of reference-route information. While important, factors such as robustness to imperfect route information, communication latency, packet loss, and uncertainty in surrounding-vehicle maneuver intentions remain outside the scope of the present work.

\begin{figure*}[!t]
    \centering
    \includegraphics[width=\textwidth]{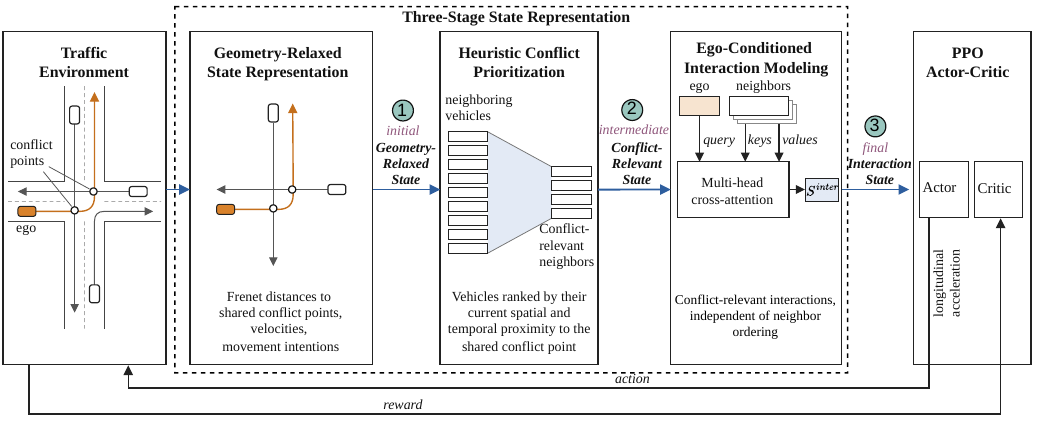}
    \caption{Overall architecture of GRC-DM. The traffic information is encoded into the Geometry-Relaxed State, reduced to the Conflict-Relevant State by heuristic conflict prioritization, and aggregated into the Interaction State by ego-conditioned multi-head cross-attention, from which the PPO actor--critic determines the longitudinal acceleration of the ego vehicle.}
    \label{fig:framework}
\end{figure*}

\subsection{Overview of the GRC-DM Framework}
Fig.~\ref{fig:framework} presents the overall architecture of the proposed \emph{GRC-DM} framework, which addresses the MDP formulated above through an end-to-end single-agent DRL pipeline. At each decision step, the traffic information is processed through a three-stage state representation before being provided to the actor--critic network.

First, the ego vehicle identifies the \emph{spatially conflicting neighboring vehicles}, whose intended paths cross or overlap with its own and which are not traveling behind it, and encodes them in the initial \emph{Geometry-Relaxed State} (Section~\ref{sec:initial_geometry}). Instead of Cartesian positions, this state describes each conflict by the longitudinal Frenet distances that the ego vehicle and the neighbor must still travel to reach their shared conflict point, together with their longitudinal velocities and movement intentions. Because the distances and velocities are measured along each vehicle's own path and the intentions are labels of its route, the state does not depend on the orientation of the intersection and is less dependent on its layout, hence the term \emph{geometry-relaxed}.

Second, heuristic conflict prioritization retains at most a fixed number of candidate neighbors, selected by their spatial and temporal proximity to the shared conflict points, which together with the ego vehicle state form the intermediate \emph{Conflict-Relevant State} (Section~\ref{sec:heuristic_conflict_prioritization}).
This step serves only as a coarse filter and does not determine how strongly each neighbor influences the decision. Third, ego-conditioned multi-head cross-attention weights each candidate neighbor by its learned relevance to the ego vehicle and aggregates them into the final \emph{Interaction State} $S^{inter}$, which is independent of the ordering of the neighbors (Section~\ref{sec:ego_conditioned_interaction}).

The \emph{Interaction State} is provided to the actor--critic network, which determines the continuous longitudinal acceleration of the ego vehicle (Section~\ref{sec:ppo_decision_making}). The resulting transitions and rewards are used to update the actor and critic networks with the PPO objective, closing the interaction loop in Fig.~\ref{fig:framework}.

\section{GRC-DM State Representation}
\label{sec:state_representation}
This section details the three-stage state-representation pipeline, which transforms the initial \emph{Geometry-Relaxed State} into the intermediate \emph{Conflict-Relevant State} and the final \emph{Interaction State} (Fig.~\ref{fig:framework}).

\subsection{Geometry-Relaxed State Representation}
\label{sec:initial_geometry}
The Geometry-Relaxed State characterizes each spatial conflict from the perspective of both vehicles, namely the ego vehicle and a spatially conflicting neighbor. For each such pair, it encodes the longitudinal Frenet distance that each vehicle must still travel to reach their shared conflict point (Appendix~\ref{app:preliminaries_frenet_space}), together with the neighbor's longitudinal velocity and movement intention, whereas the ego vehicle's longitudinal velocity, movement intention, and distance to the intersection exit are encoded only once. A neighboring vehicle is considered spatially conflicting if its intended path crosses or overlaps with that of the ego vehicle and it is not traveling behind the ego vehicle, since following vehicles adapt to the ego vehicle through car-following. Among the vehicles ahead of the ego vehicle in its lane, only the immediately preceding vehicle is included, since on a single-lane approach, the ego vehicle cannot reach the others without first reaching it.

Replacing the Cartesian positions of the vehicles with distances measured along their paths in Frenet coordinates, namely the conflict-relative distances and the ego vehicle's distance to the intersection exit, makes the state independent of the orientation of the intersection and less dependent on its layout. The remaining features are likewise independent of the orientation, since longitudinal velocities are scalars measured along each vehicle's own path and movement intentions are labels of its route. Consequently, rotating the intersection leaves the state unchanged, whereas a change in crossing angle affects it only through the distances that the vehicles must travel along their paths and through the path lengths used for normalization (described below). The state therefore reflects how far each vehicle must travel rather than where it is located, as motivated in Section~\ref{sec:introduction}.

\begin{figure}[!t]
    \centering
    \includegraphics[width=\linewidth]{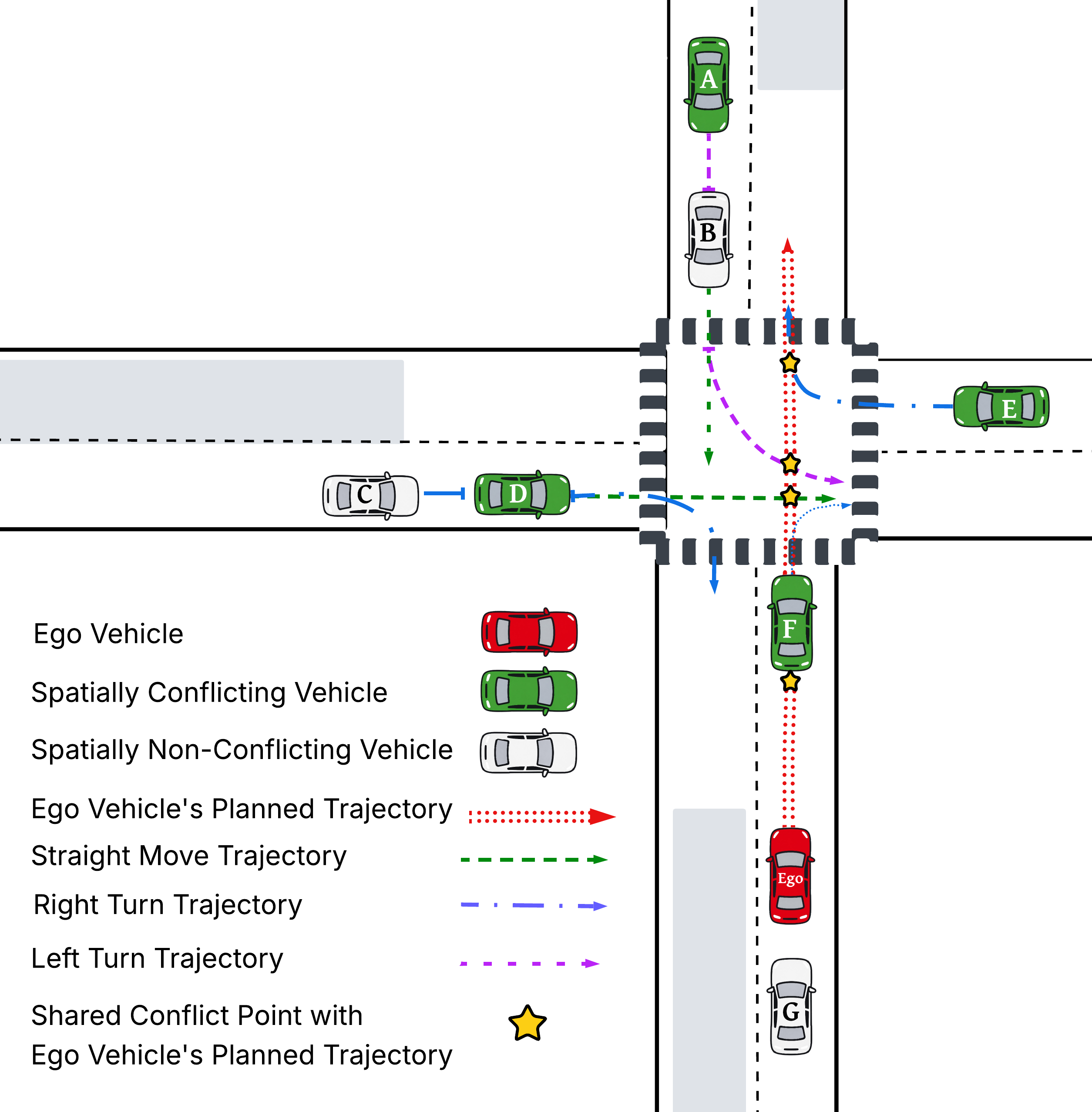}
    \caption{Construction of the spatially conflicting vehicle set from the reference paths of the ego vehicle and its neighboring vehicles.}
    \label{fig:conflicting_neighbors}
\end{figure}

At each decision step, the spatially conflicting vehicles within the control zone form the set $\mathcal{V}^{SC}$, with $N = |\mathcal{V}^{SC}|$. In Fig.~\ref{fig:conflicting_neighbors}, vehicle $G$ travels behind the ego vehicle, and the paths of vehicles $B$ and $C$ do not conflict with the ego path. Hence, $\mathcal{V}^{SC} = \{A, D, E, F\}$, comprising the preceding vehicle $F$ and the vehicles whose paths intersect the ego path.

The Geometry-Relaxed State consists of the ego vehicle state $S_{ego}$ and the states $S_i$ of the $N$ spatially conflicting vehicles:
\begin{equation}
    S = \left\{ S_{ego}, S_1, S_2, \ldots, S_N \right\}.
    \label{eq:geometry_relaxed_state}
\end{equation}
The ego vehicle state is
\begin{equation}
    S_{ego} = \left\{ \Delta s_{exit},\, v_{ego},\, \mathbf{m}_{ego} \right\},
    \label{eq:ego_state}
\end{equation}
where $\Delta s_{exit}$ is the longitudinal Frenet distance from the ego vehicle to the intersection exit, $v_{ego}$ its longitudinal velocity, and $\mathbf{m}_{ego} \in \{0,1\}^3$ its movement intention, one-hot encoded as straight, left turn, or right turn. 
Each spatially conflicting vehicle $i$ is described relative to $cp_i$, the first conflict point along the ego path that the two vehicles share:
\begin{equation}
    S_i = \left\{ \Delta s^{ego}_{cp,i},\, v_i,\, \Delta s^{nbr}_{cp,i},\, \mathbf{m}_i \right\}, \quad i \in \{1,\ldots,N\},
    \label{eq:nbr_state_space}
\end{equation}
where $v_i$ and $\mathbf{m}_i$ are the longitudinal velocity and the movement intention of vehicle $i$, and $\Delta s^{ego}_{cp,i}$ and $\Delta s^{nbr}_{cp,i}$ are the longitudinal distances that the ego vehicle and vehicle $i$, respectively, must still travel along their own reference paths to reach $cp_i$. Since each neighbor has its own conflict point, the ego vehicle's distance $\Delta s^{ego}_{cp,i}$ is part of $S_i$ rather than of $S_{ego}$.

\begin{figure*}[t]
    \centering
    \includegraphics[width=0.65\textwidth, keepaspectratio]{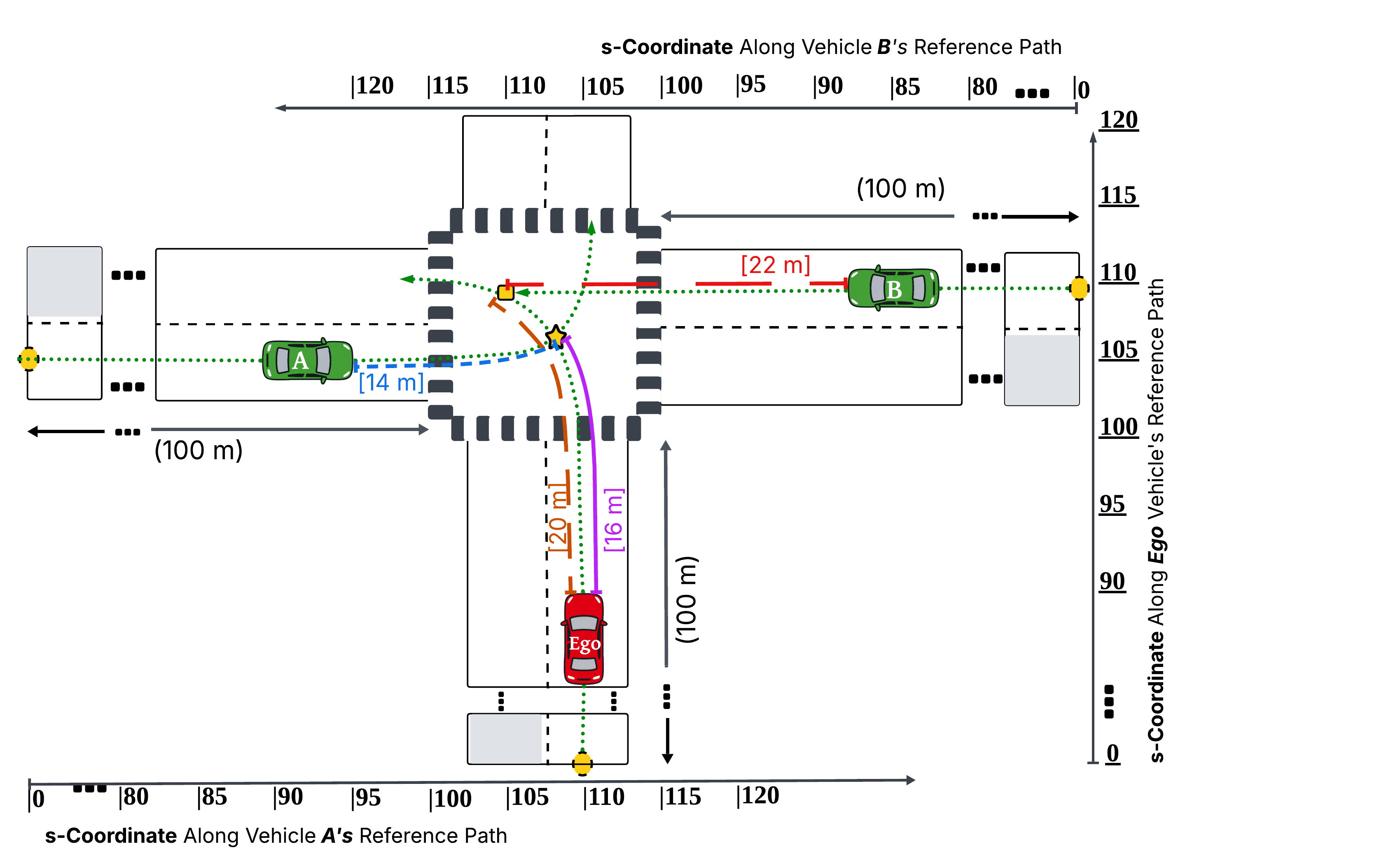}
   \caption{Longitudinal Frenet coordinates along the reference paths of the ego vehicle and the neighboring vehicles $A$ and $B$. The yellow star and square mark the conflict points $cp_A$ and $cp_B$, each of which has one coordinate along the ego path and one along the neighbor's path; bracketed values give the distances that the neighbors must still travel to their conflict points (in meters).}
    \label{fig:conflict_point_example}
\end{figure*}

To compute these distances, let $s_{ego}$ and $s_i$ denote the longitudinal Frenet coordinates of the front-bumper centers of the ego vehicle and vehicle $i$ along their own reference paths, and let $s^{ego}_{cp,i}$ and $s^{nbr}_{cp,i}$ denote the coordinates of $cp_i$ along the same two paths (Fig.~\ref{fig:conflict_point_example}). Then,
\begin{equation}
\begin{aligned}
\Delta s^{ego}_{cp,i} &= \max\!\left(s^{ego}_{cp,i} - s_{ego},\, 0\right), \\
\Delta s^{nbr}_{cp,i} &= \max\!\left(s^{nbr}_{cp,i} - s_i,\, 0\right).
\end{aligned}
\label{eq:frenet_distances}
\end{equation}

\begin{table}[t]
    \centering
    \caption{Variables of the Geometry-Relaxed State.}
    \label{tab:obs_variables}
    \resizebox{\columnwidth}{!}{%
    \begin{tabular}{
    >{\raggedright\arraybackslash}p{2.2cm}
    >{\raggedright\arraybackslash}p{8.5cm}
    >{\raggedright\arraybackslash}p{1.1cm}
    }
    \toprule
    \rowcolor[gray]{0.88} \textbf{Variable} & \textbf{Meaning} & \textbf{Range} \\
    \midrule
    \multicolumn{3}{l}{\textit{Ego vehicle state} $S_{ego}$} \\
    \midrule
    \rowcolor[gray]{0.95} $\Delta s_{exit}$ & Longitudinal Frenet distance from the ego vehicle to the intersection exit & $[0,1]$ \\
    $v_{ego}$ & Longitudinal velocity of the ego vehicle & $[0,1]$ \\
    \rowcolor[gray]{0.95} $\mathbf{m}_{ego}$ & Movement intention of the ego vehicle (one-hot: straight, left, right) & $\{0,1\}^3$ \\
    \midrule
    \multicolumn{3}{l}{\textit{State of each spatially conflicting vehicle} $S_i$} \\
    \midrule
    \rowcolor[gray]{0.95} $\Delta s^{ego}_{cp,i}$ & Longitudinal Frenet distance of the ego vehicle to the conflict point shared with vehicle $i$ & $[0,1]$ \\
    $v_i$ & Longitudinal velocity of vehicle $i$ & $[0,1]$ \\
    \rowcolor[gray]{0.95} $\Delta s^{nbr}_{cp,i}$ & Longitudinal Frenet distance of vehicle $i$ to the conflict point shared with the ego vehicle & $[0,1]$ \\
    $\mathbf{m}_i$ & Movement intention of vehicle $i$ (one-hot: straight, left, right) & $\{0,1\}^3$ \\
    \bottomrule
    \end{tabular}%
    }
\end{table}

In Fig.~\ref{fig:conflict_point_example}, the conflict point $cp_A$ (yellow star) lies at $s^{ego}_{cp,A}=106$~m and $s^{nbr}_{cp,A}=109$~m, and the vehicles are located at $s_{ego}=90$~m and $s_A=95$~m. Thus, $\Delta s^{ego}_{cp,A} = 16$~m and $\Delta s^{nbr}_{cp,A} = 14$~m. Similarly, $cp_B$ (yellow square) lies at $s^{ego}_{cp,B}=s^{nbr}_{cp,B}=110$~m, and with $s_B=88$~m, $\Delta s^{ego}_{cp,B}=20$~m and $\Delta s^{nbr}_{cp,B}=22$~m. As $cp_A$ shows, the same conflict point generally has different coordinates along the two reference paths.

Vehicle $i$ remains in $\mathcal{V}^{SC}$ until the rear bumper of either the ego vehicle or vehicle $i$ has passed $cp_i$, since the conflict point is still occupied until then. That is, vehicle $i$ is retained as long as $s_{ego} - L_{veh} \leq s^{ego}_{cp,i}$ and $s_i - L_{veh} \leq s^{nbr}_{cp,i}$, where $L_{veh}$ is the vehicle length (Table~\ref{tab:experimental_settings}). While a vehicle occupies $cp_i$, its distance in (\ref{eq:frenet_distances}) is 0, so that all distances remain non-negative.

The only exception to the above definition of $cp_i$ is a preceding vehicle on the ego vehicle's reference path, such as vehicle $F$ in Fig.~\ref{fig:conflicting_neighbors}, which shares the ego path rather than crossing it. For such a vehicle, the conflict point is taken as the position of its rear-bumper center and moves with it, so that $\Delta s^{ego}_{cp,i}$ equals the gap to the preceding vehicle and $\Delta s^{nbr}_{cp,i} = 0$. It remains in $\mathcal{V}^{SC}$ as long as it directly precedes the ego vehicle.

Each distance is normalized to $[0,1]$ by the length, within the control zone, of the reference path along which it is measured: $\Delta s_{exit}$ and $\Delta s^{ego}_{cp,i}$ by that of the ego path, and $\Delta s^{nbr}_{cp,i}$ by that of the path of vehicle $i$. Each velocity is normalized by the maximum permissible speed in the control zone (Table~\ref{tab:obs_variables}).

A shared conflict point indicates a spatial conflict, but not necessarily a potential collision, which also depends on when the two vehicles arrive. Under a constant-velocity approximation, the temporal separation of the ego vehicle and vehicle $i$ at $cp_i$ is
\begin{equation}
    \Delta\tau_i = \left| \tau^{nbr}_{cp,i} - \tau^{ego}_{cp,i} \right|, \qquad
    \tau^{ego}_{cp,i} = \frac{\Delta s^{ego}_{cp,i}}{v_{ego}}, \quad
    \tau^{nbr}_{cp,i} = \frac{\Delta s^{nbr}_{cp,i}}{v_i},
    \label{eq:temporal_separation}
\end{equation}
where $\tau^{ego}_{cp,i}$ and $\tau^{nbr}_{cp,i}$ are the estimated times of arrival (ETAs), computed from the unnormalized distances and velocities, and a smaller $\Delta\tau_i$ indicates a more critical conflict.
To avoid division by zero for stationary vehicles, the velocities in~\eqref{eq:temporal_separation} are bounded below by $\epsilon = 0.5$~m/s.
In Fig.~\ref{fig:conflict_point_example}, with $v_{ego}=9$~m/s, $v_A=2.55$~m/s, and $v_B=11$~m/s, the ego vehicle reaches $cp_A$ after 1.78~s and vehicle $A$ after 5.49~s ($\Delta\tau_A \approx 3.71$~s), whereas the ego vehicle reaches $cp_B$ after 2.22~s and vehicle $B$ after 2.00~s ($\Delta\tau_B \approx 0.22$~s). Thus, although vehicle $B$ is farther from its conflict point than vehicle $A$ (22~m versus 14~m), it poses the more critical conflict: spatial proximity does not imply temporal proximity.

The temporal separation $\Delta\tau_i$ is excluded from the state, because the constant-velocity assumption fails when vehicles brake, yield, or start from rest. It is used only where such errors have limited effect: as a coarse filter in conflict prioritization (Algorithm~\ref{alg:heuristic}) and to shape the safety reward during training (Section~\ref{sec:ppo_decision_making}). The ego-conditioned interaction model (Section~\ref{sec:ego_conditioned_interaction}) instead learns the temporal relationship directly from the distances and velocities. Since the number of spatially conflicting vehicles varies with traffic and their relevance to the decision differs, the next stage selects a compact set of conflict-relevant neighbors.

\begin{algorithm}[t]
\caption{Heuristic Conflict Prioritization}
\label{alg:heuristic}
\KwInput{Ego state $S_{ego}$, spatially conflicting set $\mathcal{V}^{SC}$, thresholds $\Delta s_{\mathrm{th}}$, $\Delta\tau_{\mathrm{th}}$, size $R$, velocity floor $\epsilon$}
\KwOutput{Ordered list $\mathcal{V}^{CR}$ of $R$ conflict-relevant neighbors (zero-padded if necessary)}
\BlankLine
$\mathcal{C} \gets \emptyset$\;
\For{each vehicle $i \in \mathcal{V}^{SC}$}{
    $\tau^{ego}_{cp,i} \gets \Delta s^{ego}_{cp,i} / \max(v_{ego}, \epsilon)$
        \tcp*{ego ETA at $cp_i$}
    $\tau^{nbr}_{cp,i} \gets \Delta s^{nbr}_{cp,i} / \max(v_i, \epsilon)$
        \tcp*{neighbor ETA at $cp_i$}
    $\Delta\tau_i \gets \left| \tau^{nbr}_{cp,i} - \tau^{ego}_{cp,i} \right|$\;
    \If{$\Delta s^{nbr}_{cp,i} \leq \Delta s_{\mathrm{th}}$ \textbf{or} $\Delta\tau_i \leq \Delta\tau_{\mathrm{th}}$}{
        $\mathcal{C} \gets \mathcal{C} \cup \{i\}$\;
    }
}
$\mathcal{V}^{CR} \gets$ first $\min(R, |\mathcal{C}|)$ vehicles of $\mathcal{C}$ sorted in ascending order of $\Delta s^{nbr}_{cp,i}$\;
Pad $\mathcal{V}^{CR}$ with zero vectors to $R$ entries\;
\Return{$\mathcal{V}^{CR}$}
\end{algorithm}

\subsection{Conflict-Relevant State Representation}
\label{sec:heuristic_conflict_prioritization}
The second stage, \emph{heuristic conflict prioritization}, reduces the variable-size set $\mathcal{V}^{SC}$ to at most $R$ \emph{conflict-relevant neighbors}, denoted $\mathcal{V}^{CR}$. It serves only as a coarse filter: it determines which neighbors the interaction model receives, but not how strongly each of them influences the decision (Section~\ref{sec:ego_conditioned_interaction}).

A vehicle $i \in \mathcal{V}^{SC}$ is retained if it is close to its conflict point in distance or close to the ego vehicle in arrival time:
\begin{equation}
    \Delta s^{nbr}_{cp,i} \leq \Delta s_{\mathrm{th}}
    \quad \lor \quad
    \Delta\tau_i \leq \Delta\tau_{\mathrm{th}},
    \label{eq:relevance_criteria}
\end{equation}
where $\Delta s^{nbr}_{cp,i}$ and $\Delta\tau_i$ are computed from the unnormalized distances and velocities (Section~\ref{sec:initial_geometry}). The two criteria are combined by a logical OR because each captures conflicts that the other misses. A slow or stopped vehicle near its conflict point has a small $\Delta s^{nbr}_{cp,i}$ but may have a large $\Delta\tau_i$, whereas a fast vehicle farther away has a large $\Delta s^{nbr}_{cp,i}$ but may have a small $\Delta\tau_i$. The thresholds are set to $\Delta s_{\mathrm{th}} = 50$~m and $\Delta\tau_{\mathrm{th}} = 5$~s based on preliminary experiments on the training scenarios. They are deliberately broad, because a neighbor that is retained unnecessarily can be down-weighted by the interaction model, whereas a neighbor that is discarded remains invisible to the policy. This breadth also matters for training, since the safety reward is computed only over the vehicles in $\mathcal{V}^{CR}$ (Section~\ref{sec:ppo_decision_making}). The reward penalizes a conflict only when $\Delta\tau_i < 0.61$~s, which lies well within $\Delta\tau_{\mathrm{th}}$; hence, the relevance criteria never exclude a vehicle that would be penalized.

The retained vehicles are sorted in ascending order of $\Delta s^{nbr}_{cp,i}$, which is measured directly rather than predicted under the constant-velocity assumption like $\Delta\tau_i$, and the first $R$ are kept. Since the subsequent interaction model is permutation invariant, this ordering only determines which vehicles are kept when more than $R$ qualify. If fewer than $R$ vehicles qualify, the remaining entries are zero vectors masked in the attention, so that the input has a fixed size without affecting the output. The ego vehicle state $S_{ego}$ and the states $S_i$ of the vehicles in $\mathcal{V}^{CR}$ form the \emph{Conflict-Relevant State}, as summarized in Algorithm~\ref{alg:heuristic}. The value of $R$ depends on the intersection layout. In general, $R$ should cover the preceding vehicle and the foremost conflicting vehicle of each other approach. For the single-lane four-way intersections considered in this work, this amounts to four vehicles, and we set $R = 5$ to leave one entry for an additional conflicting vehicle.

\begin{figure*}[t]
    \centering
    \includegraphics[width=\textwidth]{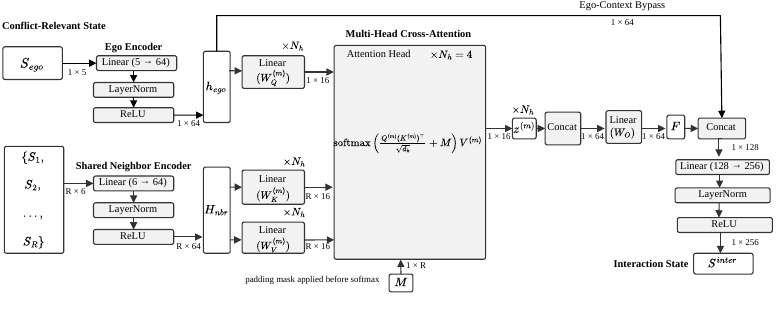}
    \caption{Ego-conditioned multi-head cross-attention. The ego state and the $R$ conflict-relevant neighbor states are encoded separately. The encoded ego state forms the query of each head, and the encoded neighbor states form the keys and values; padded neighbor entries are masked. The head outputs are concatenated and projected, combined with the encoded ego state through an ego-context bypass, and transformed into the Interaction State $S^{inter}$. Dimensions are shown for $N_h = 4$ heads.}
    \label{fig:multi_head_cross_attention}
\end{figure*}

\subsection{Interaction State Representation}
\label{sec:ego_conditioned_interaction}
The third stage aggregates the Conflict-Relevant State into the Interaction State $S^{inter}$ using ego-conditioned multi-head cross-attention (Fig.~\ref{fig:multi_head_cross_attention}). The encoded ego state forms the query, and the encoded neighbor states form the keys and values. Each neighbor therefore receives a weight that depends on both its own state and the ego state, so the relevance of a neighbor is learned from the current interaction rather than fixed by the prioritization order. Cross-attention models only the ego--neighbor relationships relevant to the ego vehicle's decision, rather than the pairwise relationships among all vehicles, as in self-attention.

The ego state $S_{ego} \in \mathbb{R}^{1 \times 5}$ and each neighbor state $S_i \in \mathbb{R}^{1 \times 6}$ (Table~\ref{tab:obs_variables}) are encoded separately:
\begin{equation}
    h_{ego} = \phi_{ego}(S_{ego}), \quad
    h_i = \phi_{nbr}(S_i), \; i = 1, \ldots, R,
    \label{eq:encoders}
\end{equation}
where $\phi_{ego}$ and $\phi_{nbr}$ each consist of a linear layer with 64 units, layer normalization, and a ReLU activation, so that $h_{ego}, h_i \in \mathbb{R}^{1 \times 64}$. The same encoder $\phi_{nbr}$ is applied to every neighbor. The encoded neighbor states are stacked into $H_{nbr} = [h_1^{\top}, \ldots, h_R^{\top}]^{\top} \in \mathbb{R}^{R \times 64}$.

For each head $m \in \{1, \ldots, N_h\}$, the query, keys, and values are
\begin{equation}
    \begin{aligned}
        Q^{(m)} &= h_{ego} W_Q^{(m)}, \\
        K^{(m)} &= H_{nbr} W_K^{(m)}, \quad
        V^{(m)} = H_{nbr} W_V^{(m)},
    \end{aligned}
    \label{eq:qkv}
\end{equation}
where $W_Q^{(m)}, W_K^{(m)}, W_V^{(m)} \in \mathbb{R}^{64 \times d_k}$ are trainable projection matrices and $d_k = 64/N_h$.
The attention weights and the head output are
\begin{equation}
    \begin{aligned}
        \alpha^{(m)} &= \operatorname{softmax}\!\left( \frac{Q^{(m)} (K^{(m)})^{\top}}{\sqrt{d_k}} + M \right), \\
        z^{(m)} &= \alpha^{(m)} V^{(m)},
    \end{aligned}
    \label{eq:attention}
\end{equation}
where $\alpha^{(m)} \in \mathbb{R}^{1 \times R}$ contains the attention weights of the $R$ neighbor entries, and the padding mask $M \in \mathbb{R}^{1 \times R}$ is $0$ for valid neighbors and $-\infty$ for zero-padded entries, so that padded entries receive zero weight. 
A single head assigns one set of weights, which must reflect all aspects of the interaction at once. Multiple heads, each with its own projections, can weight the neighbors differently and thus capture several aspects of the interaction in parallel~\cite{vaswani2017attention}. The head outputs are concatenated and projected:
\begin{equation}
    F = \operatorname{Concat}\!\left( z^{(1)}, \ldots, z^{(N_h)} \right) W_O,
    \label{eq:multihead}
\end{equation}
where $W_O \in \mathbb{R}^{64 \times 64}$ and $F \in \mathbb{R}^{1 \times 64}$. If no neighbor is present, all entries of $M$ are $-\infty$ and the softmax is undefined; $F$ is then set to zero. We use $N_h = 4$ heads, selected in preliminary experiments, so $d_k = 16$.

Since $F$ is a weighted sum of neighbor values, it reflects the ego state only indirectly, through the attention weights. The encoded ego state is therefore concatenated with $F$ through an ego-context bypass and transformed into the Interaction State:
\begin{equation}
    S^{inter} = \operatorname{ReLU}\big( \operatorname{LN}\big( \operatorname{Concat}(F, h_{ego}) W_{f} + b_{f} \big) \big),
    \label{eq:interaction_state}
\end{equation}
where $\operatorname{LN}$ denotes layer normalization, and $W_f \in \mathbb{R}^{128 \times 256}$ and $b_f \in \mathbb{R}^{1 \times 256}$ are trainable parameters, yielding $S^{inter} \in \mathbb{R}^{1 \times 256}$. The bypass further preserves the ego information when few or no neighbors are present.

The Interaction State is invariant to the order of the neighbors. The neighbors share the encoder $\phi_{nbr}$, and no positional encoding is used. Reordering the neighbors therefore reorders the rows of $K^{(m)}$ and $V^{(m)}$ and the entries of $M$ identically, which leaves the weighted sum in~\eqref{eq:attention} unchanged. Hence, $F$ and $S^{inter}$ do not depend on the order of the neighbors.

\section{PPO-Based Decision Making}
\label{sec:ppo_decision_making}

GRC-DM learns the longitudinal control policy of the ego vehicle with PPO~\cite{ppo}, an on-policy actor--critic algorithm that supports continuous actions and limits the size of each policy update through a clipped surrogate objective. This section specifies the policy input and network, the action space, and the reward function of the MDP formulated in Section~\ref{sec:problem_formulation}.

\subsection{Policy Input and Actor--Critic Network}
\label{sec:ppo_state_space}
At each decision step $t$, the Geometry-Relaxed State $S$ in~\eqref{eq:geometry_relaxed_state} is constructed from the observed traffic state and transformed into the Interaction State $S^{inter}$ in~\eqref{eq:interaction_state}, as described in Section~\ref{sec:state_representation}. We denote its value at step $t$ by $S^{inter}_t \in \mathbb{R}^{1 \times 256}$, which is the input to both the actor and the critic. The actor parameterizes the policy $\pi_\theta(\cdot \mid S^{inter}_t)$, and the critic estimates the state value $V_\varphi(S^{inter}_t)$, which is used together with the rewards to compute the advantages for the policy update by generalized advantage estimation (GAE). The encoders and the cross-attention module are trained end to end with the actor and the critic, so the relevance of each neighbor is learned from the reward without additional supervision. The network and training parameters are listed in Table~\ref{tab:experimental_settings}.

\subsection{Action Space}
\label{sec:action_space}
At each decision step, the policy selects the longitudinal acceleration $a_t$ of the ego vehicle from the continuous action space
\begin{equation}
    \mathcal{A} = \left\{ a_t \in \mathbb{R} \mid a_{\min} \leq a_t \leq a_{\max} \right\},
    \label{eq:action_space}
\end{equation}
where $a_{\min} < 0$ and $a_{\max} > 0$ are the deceleration and acceleration limits (Table~\ref{tab:experimental_settings}). Continuous actions allow fine-grained longitudinal control without requiring a predefined set of acceleration levels.

The actor outputs the mean of a Gaussian distribution with a learned, state-independent standard deviation. During training, a normalized action is sampled from this distribution for exploration, whereas during evaluation, the mean is used directly. The normalized action is clipped to $u_t \in [-1, 1]$ and mapped to $a_t$ by
\begin{equation}
    a_t = a_{\min} + \frac{u_t + 1}{2} \left( a_{\max} - a_{\min} \right).
    \label{eq:action_scaling}
\end{equation}

\subsection{Reward Function}
\label{sec:reward_function}
The reward encourages the ego vehicle to complete the crossing while keeping sufficient temporal separation from conflicting vehicles. It combines terminal rewards with a step reward:
\begin{equation}
    r_t =
    \begin{cases}
        r_{\mathrm{collision}}, & \text{collision},\\
        r_{\mathrm{success}}, & \text{successful completion},\\
        r_{\mathrm{progress}} + r_{\mathrm{safety}}, & \text{otherwise},
    \end{cases}
    \label{eq:reward}
\end{equation}
where $r_{\mathrm{collision}} = -10$ and $r_{\mathrm{success}} = 15$ are the terminal rewards. The step reward applies at all other decision steps and consists of $r_{\mathrm{progress}}$, which rewards forward movement, and $r_{\mathrm{safety}}$, which penalizes insufficient temporal separation, as defined below.
A timeout, that is, reaching the time limit of the episode, yields no terminal reward, because the ego vehicle already loses the success reward and an additional penalty could encourage risky crossings.

\subsubsection{Progress Reward}
Let $d_t \in [0,1]$ denote the distance traveled by the ego vehicle from its entry into the control zone up to decision step $t$, normalized by the length of its reference path within the zone. The progress reward is proportional to the distance that the ego vehicle travels between two consecutive decision steps:
\begin{equation}
    r_{\mathrm{progress}} = 10 \left( d_t - d_{t-1} \right).
    \label{eq:progress_reward}
\end{equation}
Without discounting, the progress rewards collected before the terminal step $T$ sum to $10\,d_{T-1} \leq 10$ and thus depend only on the distance traveled, not on the time taken. This has two implications. First, driving slowly yields no additional progress reward, whereas discounting favors earlier completion. Second, the collision penalty of $-10$ is at least as large in magnitude as the undiscounted progress reward accumulated in an episode, so progress alone does not outweigh a collision.

\subsubsection{Safety Reward}
The safety reward is negative when the ego vehicle and a conflict-relevant neighbor are predicted to arrive at their shared conflict point at nearly the same time, and zero otherwise:
\begin{equation}
    \begin{aligned}
        r_{\mathrm{safety}} &= -\sum_{i \in \mathcal{V}^{CR}} p_i, \\
        p_i &=
        \begin{cases}
            e^{-10\, \Delta\tau_i^{norm}}, & \Delta\tau_i^{norm} < \Delta\tau_{\mathrm{safe}}^{norm},\\
            0, & \text{otherwise},
        \end{cases}
    \end{aligned}
    \label{eq:safety_reward}
\end{equation}
where $p_i$ is the penalty for the conflict between the ego vehicle and neighbor $i$. The sum covers only the non-padded neighbors in $\mathcal{V}^{CR}$, so that every penalty relates to a conflict that the policy observes. The temporal separation $\Delta\tau_i$ in~\eqref{eq:temporal_separation} is normalized by
\begin{equation}
    \Delta\tau_i^{norm} = \tanh\left( \frac{\Delta\tau_i}{3~\mathrm{s}} \right) \in [0,1),
    \label{eq:normalized_separation}
\end{equation}
where $0$ corresponds to simultaneous arrival. Below the threshold $\Delta\tau_{\mathrm{safe}}^{norm} = 0.2$ ($\Delta\tau_i \approx 0.61$~s), the penalty grows exponentially from approximately $0.14$ to $1$ as $\Delta\tau_i$ approaches zero, which encourages the ego vehicle to increase the separation by adjusting its speed. For the preceding vehicle, $\Delta s^{nbr}_{cp,i} = 0$, so $\Delta\tau_i$ reduces to the time gap between the two vehicles, and the same term discourages unsafe following. All parameters of this term were selected empirically.

Overall, the step reward balances progress and temporal safety, whereas the terminal rewards reflect the outcome of the crossing.

\begin{figure}[t]
    \centering
    \includegraphics[width=0.89\linewidth, height=0.29\textheight, keepaspectratio]{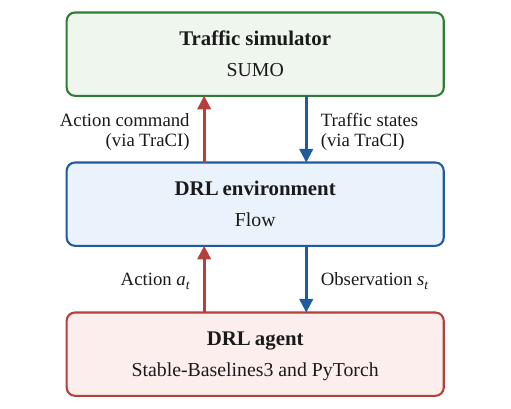}
    \caption{Simulation and learning framework. SUMO simulates the traffic and provides the traffic states to Flow. Flow converts these states into observations $s_t$ for the DRL agent, implemented with Stable-Baselines3 and PyTorch. The agent returns actions $a_t$, which Flow applies to SUMO through TraCI.}
    \label{fig:setup}
\end{figure}

\begin{table}[t]
    \centering
    \caption{Simulation, traffic, model, and training settings. The model settings refer to GRC-DM. The training settings apply to GRC-DM, its ablation variants, and the ``-Obs'' versions of the benchmarks (Section~\ref{sec:agent_variants}). The acceleration limits apply to all vehicles and methods except the original versions of the learning-based benchmarks, which use their published actions.}
    \label{tab:experimental_settings}
    \resizebox{\columnwidth}{!}{%
    \begin{tabular}{p{0.3cm}>{\raggedright\arraybackslash}p{4.9cm}r}
        \toprule
        \rowcolor[gray]{0.88} & \textbf{Parameter} & \textbf{Value} \\
        \midrule
        \multirow{13}{*}{\begin{turn}{90}Simulation\end{turn}}
            & \cellcolor[gray]{0.95} Traffic simulator & \cellcolor[gray]{0.95} SUMO \\
            & Approach control-zone length & 100~m \\
            & \cellcolor[gray]{0.95} Departure control-zone length & \cellcolor[gray]{0.95} 20~m \\
            & Lane width & 3.2~m \\
            & \cellcolor[gray]{0.95} Vehicle length & \cellcolor[gray]{0.95} 5~m \\
            & Maximum acceleration $a_{\max}$ & $2.6~\mathrm{m/s^2}$ \\
            & \cellcolor[gray]{0.95} Maximum deceleration $a_{\min}$ & \cellcolor[gray]{0.95} $-4.5~\mathrm{m/s^2}$ \\
            & Maximum speed & $30~\mathrm{m/s}$ \\
            & \cellcolor[gray]{0.95} Simulation step & \cellcolor[gray]{0.95} 0.25~s \\
            & Decision interval & 0.25~s \\
            & \cellcolor[gray]{0.95} Ego-vehicle insertion time & \cellcolor[gray]{0.95} 50~s \\
            & Episode end time & 180~s \\
            & \cellcolor[gray]{0.95} Ego-vehicle time limit & \cellcolor[gray]{0.95} 130~s \\
        \midrule
        \multirow{5}{*}{\begin{turn}{90}Traffic\end{turn}}
            & \cellcolor[gray]{0.95} Background-vehicle model & \cellcolor[gray]{0.95} IDM + SUMO junction model \\
            & Vehicle-arrival process & Poisson \\
            & \cellcolor[gray]{0.95} Available movements & \cellcolor[gray]{0.95} Straight, left, right \\
            & Training arrival rates $\lambda$ & $\{150,200,\dots,450\}$~veh/h \\
            & \cellcolor[gray]{0.95} Training movement vectors $\boldsymbol{p}$ & \cellcolor[gray]{0.95} 150 \\
        \midrule
        \multirow{6}{*}{\begin{turn}{90}Model\end{turn}}
            & \cellcolor[gray]{0.95} Attention heads & \cellcolor[gray]{0.95} 4 \\
            & Embedding dimension & 64 \\
            & \cellcolor[gray]{0.95} Feature dimension & \cellcolor[gray]{0.95} 256 \\
            & Actor hidden layers & $[256, 256]$ \\
            & \cellcolor[gray]{0.95} Critic hidden layers & \cellcolor[gray]{0.95} $[256, 256]$ \\
            & Activation function & ReLU \\
        \midrule
        \multirow{10}{*}{\begin{turn}{90}Training\end{turn}}
            & \cellcolor[gray]{0.95} Training timesteps & \cellcolor[gray]{0.95} $1.0\times10^{6}$ \\
            & Discount factor $\gamma$ & 0.98 \\
            & \cellcolor[gray]{0.95} GAE parameter $\lambda_{\mathrm{GAE}}$ & \cellcolor[gray]{0.95} 0.95 \\
            & PPO clip range $\epsilon_{\mathrm{clip}}$ & 0.25 \\
            & \cellcolor[gray]{0.95} Batch size & \cellcolor[gray]{0.95} 256 \\
            & Optimization epochs & 10 \\
            & \cellcolor[gray]{0.95} Learning rate (linear decay) & \cellcolor[gray]{0.95} $3\times10^{-4}\rightarrow10^{-5}$ \\
            & Entropy coefficient & 0.01 \\
            & \cellcolor[gray]{0.95} Max gradient norm & \cellcolor[gray]{0.95} 0.5 \\
            & Optimizer & Adam \\
        \bottomrule
    \end{tabular}%
    }
\end{table}

\begin{figure*}[!t]
    \centering
    \begin{subfigure}[t]{0.31\textwidth}
        \centering
        \includegraphics[width=\linewidth]{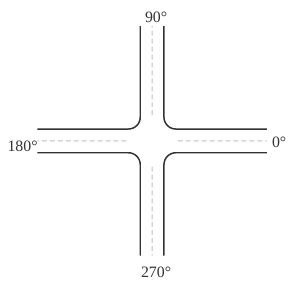}
        \caption{Orthogonal (training)}
        \label{fig:intersection_a}
    \end{subfigure}
    \hfill
    \begin{subfigure}[t]{0.31\textwidth}
        \centering
        \includegraphics[width=\linewidth]{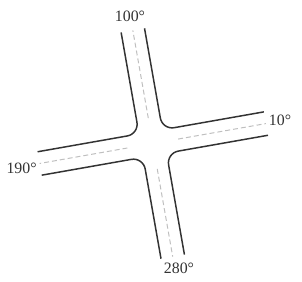}
        \caption{Rotated orthogonal}
        \label{fig:intersection_b}
    \end{subfigure}
    \hfill
    \begin{subfigure}[t]{0.29\textwidth}
        \centering
        \includegraphics[width=\linewidth]{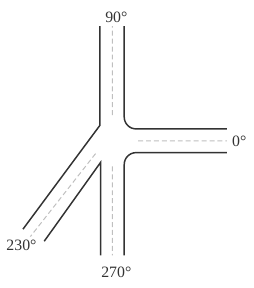}
        \caption{Single deviation}
        \label{fig:intersection_c}
    \end{subfigure}

    \par\vspace{0.4em}

    \begin{subfigure}[t]{0.31\textwidth}
        \centering
        \includegraphics[width=\linewidth]{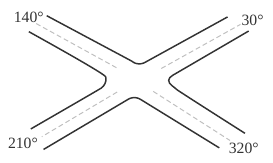}
        \caption{Paired deviation}
        \label{fig:intersection_d}
    \end{subfigure}
    \hfill
    \begin{subfigure}[t]{0.31\textwidth}
        \centering
        \includegraphics[width=\linewidth]{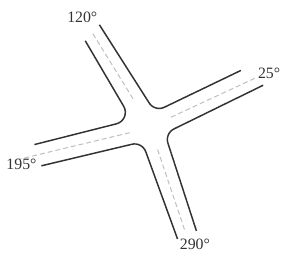}
        \caption{Nonuniform deviation}
        \label{fig:intersection_e}
    \end{subfigure}
    \hfill
    \begin{subfigure}[t]{0.31\textwidth}
        \centering
        \includegraphics[width=\linewidth]{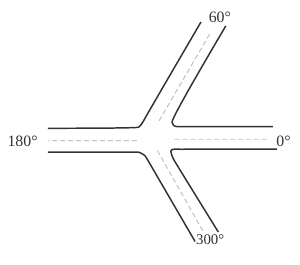}
        \caption{Opposing deviation}
        \label{fig:intersection_f}
    \end{subfigure}

    \caption{Intersection geometries. All learning-based methods are trained only on geometry~(\subref{fig:intersection_a}); geometries~(\subref{fig:intersection_b})--(\subref{fig:intersection_f}) are used only for evaluation. All geometries have the same lane width and control-zone dimensions. The labeled angles indicate the directions of the incoming lanes.}
    \label{fig:intersection_geometries}
\end{figure*}

\section{Experimental Setup}
\label{sec:experimental_setup}
This section describes the simulation environment, the evaluated methods, the training procedure, the evaluation scenarios, and the performance metrics. The methods are compared in three tests. The \emph{safety and efficiency test} evaluates them on the training geometry under varying traffic demands (Section~\ref{sec:safety_efficiency}), the \emph{ordering robustness test} examines whether their decisions depend on the order of the neighbors in the state (Section~\ref{sec:permutation_invariance}), and the \emph{geometry generalization test} evaluates them on intersection geometries not seen during training (Section~\ref{sec:geometry_robustness}).

\subsection{Simulation Environment}
\label{sec:simulation_environment}

Traffic is simulated in SUMO~\cite{sumo}, and GRC-DM is implemented with Stable-Baselines3~\cite{stable-baselines3} and PyTorch~\cite{pytorch}. Flow~\cite{flow} connects the agent to SUMO through the TraCI interface~\cite{Wegener2008TraCI}, as shown in Fig.~\ref{fig:setup}. At each decision step, the state is constructed from the traffic information in SUMO. The output of each evaluated method is converted into a longitudinal acceleration and applied to the ego vehicle. The simulation settings and the settings of GRC-DM are listed in Table~\ref{tab:experimental_settings}, and all experiments were run on an Intel Xeon Silver 4116 CPU.

The four-way, single-lane, unsignalized intersection and its control zone follow Section~\ref{sec:system_model}. The orthogonal geometry in Fig.~\ref{fig:intersection_geometries}\subref{fig:intersection_a} is used for training, and the geometries in Fig.~\ref{fig:intersection_geometries}\subref{fig:intersection_b}--\subref{fig:intersection_f} are used only to evaluate generalization to unseen geometries. Vehicles arrive on each incoming lane according to a Poisson process with rate $\lambda$. Each vehicle, including the ego vehicle, goes straight, turns left, or turns right with probabilities $\boldsymbol{p}=[p_{\mathrm{s}},p_{\mathrm{l}},p_{\mathrm{r}}]$, which are sampled as
\begin{equation}
    \boldsymbol{p} \sim \operatorname{Dir}(\alpha_{\mathrm{s}},\alpha_{\mathrm{l}},\alpha_{\mathrm{r}}), \quad \alpha_{\mathrm{s}},\alpha_{\mathrm{l}},\alpha_{\mathrm{r}} \sim \mathcal{U}(0,1).
    \label{eq:dirichlet}
\end{equation}
This sampling produces diverse and often asymmetric movement patterns. The arrival rates and movement probabilities used for training and evaluation are described in the following subsections.

The ego vehicle is inserted at the start of the control zone at $t=50$~s, so that background traffic is already present. Its longitudinal acceleration is set by the evaluated method, and SUMO's built-in safety checks are disabled for it through the TraCI speed mode, so that collisions can occur. All other vehicles follow the Intelligent Driver Model (IDM) for car-following and SUMO's junction model for right-of-way among each other. In line with Section~\ref{sec:system_model}, they do not yield to the ego vehicle at the junction. 
An episode ends with success when the ego vehicle leaves the control zone $20$~m after the intersection, with a collision, or with a timeout at $t=180$~s. Since the ego vehicle is inserted at $t=50$~s, it has at most $130$~s to pass through the control zone.

\begin{table}[t]
    \centering
    \footnotesize
    \caption{Evaluated methods. The State column lists the input features, the selected vehicles, and the aggregation into the policy input. Benchmarks are listed in their original form; the ``-Obs'' versions keep the listed state but use the PPO algorithm, reward, and continuous action space of GRC-DM (without cross-attention). dist.: distance; pos.: position; cont./disc.: continuous/discrete action.}
    \label{tab:methods}
    \setlength{\tabcolsep}{3.5pt}
    \begin{tabularx}{\columnwidth}{@{} >{\centering\arraybackslash}p{0.6cm} >{\raggedright\arraybackslash}p{1.95cm} >{\raggedright\arraybackslash}X >{\raggedright\arraybackslash}p{1.35cm} @{}}
        \toprule
        \rowcolor[gray]{0.88} & \textbf{Method} & \textbf{State: features $\rightarrow$ selection $\rightarrow$ aggregation} & \textbf{Policy} \\
        \midrule
        \multirow[c]{2}{*}[0.12cm]{\rotatebox[origin=c]{90}{Proposed}}
            & \cellcolor[gray]{0.95} \textbf{GRC-DM}\rule[-0.75cm]{0pt}{1.2cm}
            & \cellcolor[gray]{0.95} Frenet dist., speed, intention $\rightarrow$ top-$R$ prioritized $\rightarrow$ cross-attention
            & \cellcolor[gray]{0.95} PPO, cont. \\
        \midrule
        \multirow{7}{*}{\rotatebox[origin=c]{90}{Ablation Variants}}
            & \cellcolor[gray]{0.95} GRC-DM-\newline NoAttn
            & \cellcolor[gray]{0.95} Frenet dist., speed, intention $\rightarrow$ top-$R$ prioritized $\rightarrow$ concatenation
            & \cellcolor[gray]{0.95} PPO, cont. \\
            & GRC-DM-\newline NoFrenet
            & Cartesian pos., speed, intention $\rightarrow$ top-$R$ prioritized $\rightarrow$ cross-attention
            & PPO, cont. \\
            & \cellcolor[gray]{0.95} GRC-DM-\newline NoFrenet-NoAttn
            & \cellcolor[gray]{0.95} Cartesian pos., speed, intention $\rightarrow$ top-$R$ prioritized $\rightarrow$ concatenation
            & \cellcolor[gray]{0.95} PPO, cont. \\
        \midrule
        \multirow{12}{*}{\rotatebox[origin=c]{90}{Benchmarks}}
            & MT-DQN~\cite{kai2020multi}
            & Cartesian pos. (relative to ego), speed, heading, task vector $\rightarrow$ 5 nearest $\rightarrow$ concatenation
            & DQN, disc. \\
            & \cellcolor[gray]{0.95} Dueling DQL~\cite{shu2021driving}
            & \cellcolor[gray]{0.95} Cartesian pos. and velocity (global) $\rightarrow$ 5 nearest $\rightarrow$ concatenation 
            & \cellcolor[gray]{0.95} Dueling DQL, disc. \\
            & IER-DQN~\cite{Kurzer2021Generalizing}
            & Occupancy times of the ego-path patches (no per-vehicle entries) $\rightarrow$ concatenation
            & DQN, disc. \\
            & \cellcolor[gray]{0.95} TTC~\cite{cosgun2017towards}
            & \cellcolor[gray]{0.95} Arrival time at conflict points (all conflicting vehicles)
            & \cellcolor[gray]{0.95} Threshold rule \\
        \bottomrule
    \end{tabularx}
\end{table}

\subsection{Evaluated Methods}
\label{sec:agent_variants}
GRC-DM is compared with three ablation variants and four benchmark methods, summarized in Table~\ref{tab:methods}. 

\subsubsection{Ablation Variants}
Three ablation variants assess the contributions of the two main components of GRC-DM, the Frenet distances in the state and the ego-conditioned cross-attention. All variants share the conflict prioritization, PPO algorithm, reward, and action space of GRC-DM.

\textbf{GRC-DM-NoAttn} removes the cross-attention and feeds the \emph{Conflict-Relevant State} directly to the actor--critic network as a vector concatenated in prioritization order. It therefore assesses the combined effect of attention-based interaction modeling and permutation invariance.

\textbf{GRC-DM-NoFrenet} replaces the three Frenet distances in the state with Cartesian positions. A single 2D position of the ego vehicle relative to the junction center, along the global SUMO axes, is included in the ego state and replaces both $\Delta s_{exit}$ and the distances $\Delta s^{ego}_{cp,i}$ in the neighbor states. The distance $\Delta s^{nbr}_{cp,i}$ of each neighbor is replaced by its 2D position in the ego frame. All other state components remain unchanged. 
Conflict-point positions are not added, because within a given geometry they are fixed and implicitly determined by the vehicles' positions and movement intentions.

\textbf{GRC-DM-NoFrenet-NoAttn} combines both modifications, so that the effect of each component can be assessed with and without the other.

Since the conflict prioritization and the safety reward still rely on path-based information, the two NoFrenet variants may underestimate the full effect of the geometry-relaxed representation.

\subsubsection{Benchmark Methods}
The benchmarks comprise three learning-based methods and one rule-based method, all introduced in Section~\ref{sec:related_work}. MT-DQN~\cite{kai2020multi} and Dueling DQL~\cite{shu2021driving} are selected because they rely on Cartesian vehicle states, the most common design in the literature. MT-DQN expresses these states relative to the ego vehicle, whereas Dueling DQL expresses them along the fixed axes of the intersection. IER-DQN~\cite{Kurzer2021Generalizing} is selected because, like GRC-DM, it describes traffic along the ego path and was designed to generalize across intersection layouts. Finally, TTC~\cite{cosgun2017towards} serves as a reference for rule-based decision-making without learning.

The learning-based benchmarks are used in two versions to separate the effect of the observation from that of the learning algorithm, reward, and action space. The \textbf{original versions} are re-implemented in custom code in the same SUMO environment, with their published observations, learning algorithms, rewards, and discrete actions. Dueling DQL and IER-DQN therefore select from accelerations of $\{-5, 0, 5\}$ and $\{-3, 0, 3\}$~m/s$^2$, respectively, which partly exceed the range of GRC-DM. The transfer learning between driving tasks in~\cite{shu2021driving} is omitted, because a single policy is trained for all movements. IER-DQN is trained with its published termination, in which near collisions also end the episode. During evaluation, however, an episode ends only with a success, a collision, or a timeout for all methods. The original versions are used in the safety and efficiency test and, except for IER-DQN, in the ordering robustness test.

The \textbf{``-Obs'' versions} retain only the observation of each benchmark and feed it as a concatenated vector to the PPO actor--critic network of GRC-DM, with its reward and action space. The Cartesian positions of MT-DQN-Obs and Dueling DQL-Obs are given in meters, as in GRC-DM-NoFrenet. The ``-Obs'' versions are only used in the geometry test (Section~\ref{sec:geometry_robustness}). Since they differ from GRC-DM-NoAttn only in the observation, differences in generalization can be attributed to it.

TTC lets the ego vehicle proceed only if the lowest time-to-collision among all vehicles exceeds a threshold. Otherwise, the ego vehicle decelerates to stop at the stop line. Once inside the intersection, it no longer yields. The threshold is set to 4~s, which is approximately the time the ego vehicle needs to cross the intersection from standstill at its maximum acceleration. TTC is used only in the safety and efficiency test, because it involves no training and has no ordered neighbor state.

\subsection{Training Configuration and Procedure}
\label{sec:training}
All learning-based methods in Table~\ref{tab:methods} are trained on the orthogonal geometry (Fig.~\ref{fig:intersection_a}) with the same traffic distribution. Before training, the parameters $\alpha_{\mathrm{s}}$, $\alpha_{\mathrm{l}}$, and $\alpha_{\mathrm{r}}$ are drawn once, and a set of 150 movement-probability vectors $\boldsymbol{p}$ is sampled according to~\eqref{eq:dirichlet}. The same random seed is used for all methods, so that they are trained with the same 150 vectors. In each episode, one of these vectors is selected uniformly at random, and the arrival rate $\lambda$ is sampled independently for each of the four incoming lanes from $\{150,200,\dots,450\}$~veh/h. Both the movement pattern and the traffic demand therefore vary between episodes.

GRC-DM is trained with PPO for $1.0\times10^{6}$ timesteps. The settings in Table~\ref{tab:experimental_settings} were tuned empirically for GRC-DM and are applied without further tuning to the three ablation variants and the ``-Obs'' versions of the benchmarks, which are trained for the same number of timesteps. These methods therefore differ from GRC-DM only in one or more stages of the state representation (Section~\ref{sec:state_representation}).

The original versions of the benchmarks are trained with the learning algorithms proposed in their respective papers. For IER-DQN and Dueling DQL, the learning rate, discount factor, and batch size are also taken from these papers~\cite{Kurzer2021Generalizing, shu2021driving}. For MT-DQN, these values are not reported~\cite{kai2020multi}, and we use a learning rate of $10^{-2}$, a discount factor of $0.99$, and a batch size of $64$. IER-DQN and MT-DQN are trained for $1.0\times10^{6}$ timesteps, whereas Dueling DQL is trained for $0.8\times10^{6}$ timesteps, since longer training did not improve its reward.

\begin{table}[t]
    \centering
    \caption{Traffic-demand scenarios used for evaluation. The demand levels Low (L), Medium (M), and High (H) correspond to arrival rates of 110--190, 235--315, and 360--440~veh/h per incoming lane, respectively.}
    \label{tab:eval2}
    \begin{tabular}{ll}
        \toprule
        \rowcolor[gray]{0.88} \textbf{Scenario} & \textbf{Demand level per incoming lane} \\
        \midrule
        \rowcolor[gray]{0.95} Uniform-Low & $L,L,L,L$ \\
        Low/Medium-Mixed & $L,L,M,M$ \\
        \rowcolor[gray]{0.95} Uniform-Medium & $M,M,M,M$ \\
        Single-High & $H,M,M,M$ \\
        \rowcolor[gray]{0.95} Dual-High & $H,H,M,M$ \\
        Uniform-High & $H,H,H,H$ \\
        \bottomrule
    \end{tabular}
\end{table}

\subsection{Evaluation Scenarios}
\label{sec:evaluation_scenarios}
During evaluation, the learned policies obtained at the end of training are used without further updates and act deterministically. Each episode is generated with a new random seed that is not used in training. The same seeds are used for all methods, so that they face the same ego movements, arrival rates, and vehicle arrivals.

Each method is evaluated on 2,400 episodes per geometry, consisting of 400 episodes for each of the six traffic-demand scenarios in Table~\ref{tab:eval2}. In the safety and efficiency test, GRC-DM and its ablation variants are compared with TTC and the original versions of the learning-based benchmarks on the training geometry (Fig.~\ref{fig:intersection_a}). In the geometry generalization test, GRC-DM, its ablation variants, and the ``-Obs'' versions are evaluated on all six geometries in Fig.~\ref{fig:intersection_geometries}, five of which are not seen during training. The ordering robustness test instead uses separately recorded states, as described in Section~\ref{sec:permutation_invariance}.

Each scenario assigns a low, medium, or high demand level to each of the four incoming lanes. If a scenario combines different levels, they are randomly distributed over the lanes in each episode. The arrival rate $\lambda$ of each incoming lane is then sampled uniformly from the range of its assigned level. Unlike the discrete training rates, these ranges are continuous, and the low-demand range includes rates below those used in training. In addition, new parameters $\alpha_{\mathrm{s}}$, $\alpha_{\mathrm{l}}$, and $\alpha_{\mathrm{r}}$ and a new movement-probability vector $\boldsymbol{p}$ are sampled in each episode according to~\eqref{eq:dirichlet}. The movement patterns are therefore more diverse than in training, where the parameters are drawn only once.

\subsection{Performance Metrics}
\label{sec:metrics}
Each method is assessed in terms of safety and efficiency. All metrics are computed from $N_{\mathrm{ep}}$ evaluation episodes on one intersection geometry (Fig.~\ref{fig:intersection_geometries}), where $N_{\mathrm{ep}}=400$ for a single demand scenario (Table~\ref{tab:eval2}) and $N_{\mathrm{ep}}=2{,}400$ when all six scenarios are combined.

\emph{Collision, Timeout, and Success Rates:} Safety is measured by the collision rate
\begin{equation}
    R_{\mathrm{col}} = \frac{N_{\mathrm{col}}}{N_{\mathrm{ep}}}\times 100,
    \label{eq:collision_rate}
\end{equation}
where $N_{\mathrm{col}}$ is the number of these episodes that end with a collision of the ego vehicle. The timeout rate $R_{\mathrm{to}}$ is defined analogously from the number $N_{\mathrm{to}}$ of episodes in which the ego vehicle neither collides nor leaves the control zone within its time limit of $130$~s. It reveals overly cautious behavior that a low collision rate alone would hide. The remaining $N_{\mathrm{succ}} = N_{\mathrm{ep}} - N_{\mathrm{col}} - N_{\mathrm{to}}$ episodes are successful, so the success rate is $R_{\mathrm{succ}} = 100 - R_{\mathrm{col}} - R_{\mathrm{to}}$.

\emph{Travel Time:} Efficiency is measured by the mean travel time over the successful episodes of each method,
\begin{equation}
    \overline{T}_{\mathrm{trav}} = \frac{1}{N_{\mathrm{succ}}} \sum_{i=1}^{N_{\mathrm{succ}}} \left( t_{\mathrm{exit}}^{(i)} - t_{\mathrm{entry}}^{(i)} \right),
    \label{eq:travel_time}
\end{equation}
where $t_{\mathrm{entry}}^{(i)}$ and $t_{\mathrm{exit}}^{(i)}$ are the simulation times at which the ego vehicle is inserted at the start of the control zone and leaves it, respectively, in the $i$-th successful episode. Episodes that end in a collision or a timeout have no exit time and are therefore excluded. Since a method with many timeouts is thus evaluated only on the episodes that it completes in time, the travel time must be interpreted together with the timeout rate.

The overall results in Figs.~\ref{fig:safety_efficiency} and~\ref{fig:geometry_overview} are reported with $\pm$ one standard error. It is computed over all evaluation episodes for the collision and timeout rates and over the successful episodes for the travel time.

\section{Results and Performance Evaluation}
\label{sec:results_and_discussion}
This section examines the training convergence of the learning-based methods and presents the results of the three tests introduced in Section~\ref{sec:experimental_setup}.

\begin{figure*}[!t]
    \centering
    \includegraphics[width=\textwidth]{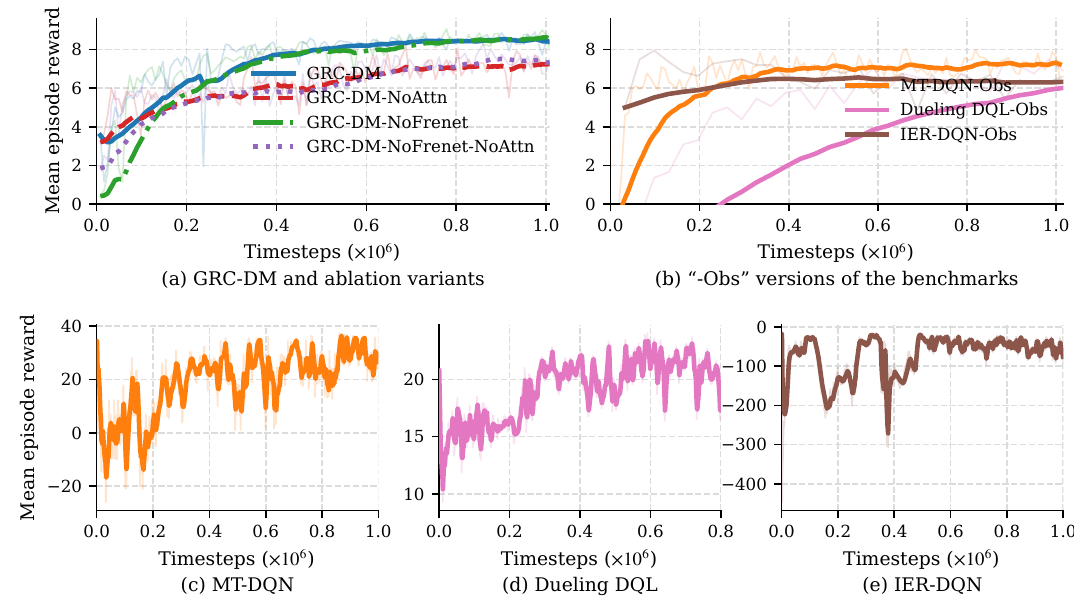}
    \caption{Mean episode reward during training: (a)~GRC-DM and its ablation variants, (b)~the ``-Obs'' versions of the benchmarks, and the original versions of (c)~MT-DQN, (d)~Dueling DQL, and (e)~IER-DQN. Thick lines show smoothed values, and thin lines show the values before smoothing. The methods in (a) and (b) share the same reward function, whereas those in (c)--(e) use their published rewards.}
    \label{fig:train_reward}
\end{figure*}

\subsection{Training Convergence}
\label{sec:training_convergence}
Fig.~\ref{fig:train_reward} shows the mean episode reward of the learning-based methods during training. GRC-DM, its ablation variants, and the ``-Obs'' versions of the benchmarks are trained with the same reward function, so their values can be compared directly (Fig.~\ref{fig:train_reward}(a) and~(b)). The original benchmarks use their published rewards, so their curves only show how the training of each method progresses (Fig.~\ref{fig:train_reward}(c)--(e)).

The rewards of GRC-DM and its ablation variants rise quickly during the first $0.3\times10^{6}$ timesteps, increase more slowly afterwards, and change only slightly toward the end of training. The two variants with cross-attention, GRC-DM and GRC-DM-NoFrenet, reach a final reward of approximately 8.5, whereas the two variants without it reach approximately 7.3. The ego-conditioned cross-attention therefore leads to a higher reward with both state representations. In contrast, replacing the Frenet distances with Cartesian positions hardly changes the final reward. The training reward alone thus does not reveal whether a policy generalizes to other geometries, as Section~\ref{sec:geometry_robustness} shows.

The ``-Obs'' versions differ from GRC-DM-NoAttn only in the observation, so GRC-DM-NoAttn is their direct reference. MT-DQN-Obs and IER-DQN-Obs level off early and reach final rewards of approximately 7.2 and 6.3, respectively. Dueling DQL-Obs learns more slowly. It reaches approximately 6.0 and still increases at the end of training.

The rewards of the original benchmarks fluctuate more strongly, but all three are higher on average in the second half of training than in the first. For MT-DQN and IER-DQN, the fluctuations are partly explained by the large collision penalties in their rewards, because a few additional collisions change the mean reward considerably.

\begin{figure*}[!t]
    \centering
    \includegraphics[width=\textwidth]{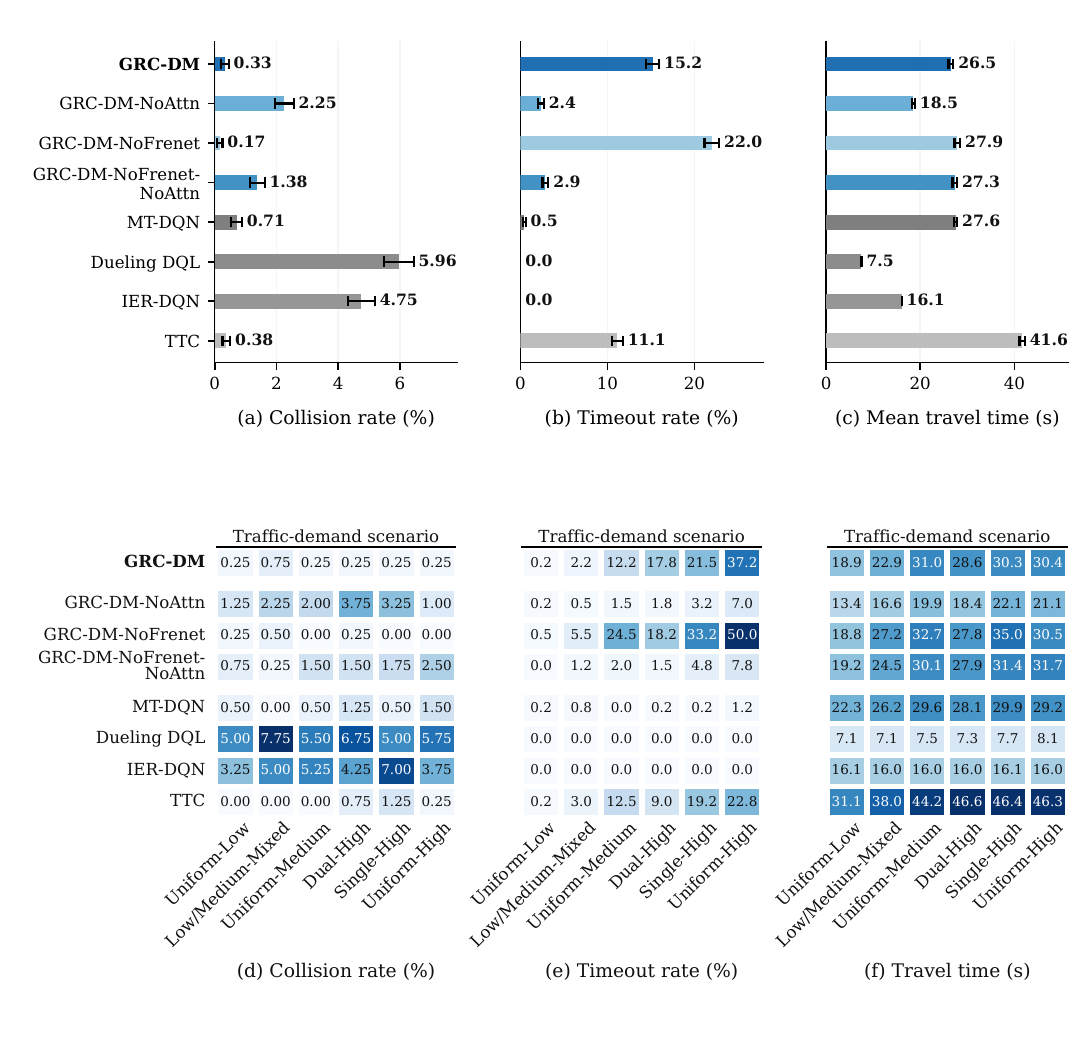}
    \caption{Safety and efficiency on the training geometry. Top: (a)~collision rate, (b)~timeout rate, and (c)~mean travel time over all six traffic-demand scenarios, with error bars showing $\pm$ one standard error. Bottom: (d)~collision rate, (e)~timeout rate, and (f)~mean travel time for each scenario in Table~\ref{tab:eval2}. In (d)--(f), darker cells indicate higher values, and each panel has its own color scale.}
    \label{fig:safety_efficiency}
\end{figure*}

\subsection{Safety and Efficiency under Varying Traffic Demands}
\label{sec:safety_efficiency}
This test compares GRC-DM with its ablation variants, the original versions of the learning-based benchmarks, and TTC on the training geometry (Fig.~\ref{fig:intersection_a}) under the six traffic-demand scenarios in Table~\ref{tab:eval2}. The results are shown in Fig.~\ref{fig:safety_efficiency}. Since the original benchmarks also differ from GRC-DM in their learning algorithm, reward, and action space, these results compare complete methods. The effect of the observation alone is examined with the ``-Obs'' versions in Section~\ref{sec:geometry_robustness}.

GRC-DM collides in 0.33\% of all episodes, compared with 0.71\% for MT-DQN, 4.75\% for IER-DQN, and 5.96\% for Dueling DQL. Its collision rate is 0.25\% in five of the six scenarios and 0.75\% in the remaining one, so it does not increase with the traffic demand. The collision rate of the rule-based TTC (0.38\%) is comparable to that of GRC-DM.

The timeouts of GRC-DM, in contrast, depend strongly on the traffic demand. They are rare under Uniform-Low and Low/Medium-Mixed (0.2\% and 2.2\%) but reach 37.2\% under Uniform-High. Since the background vehicles do not yield to the ego vehicle, sufficiently large gaps become rarer in dense traffic, and GRC-DM tends to wait rather than accept a higher collision risk. TTC shows a similar pattern, with timeout rates between 0.2\% and 22.8\%. Over all scenarios, GRC-DM has more timeouts than TTC (15.2\% versus 11.1\%), but its successful crossings are considerably faster (26.5~s versus 41.6~s).

MT-DQN is the strongest learning-based benchmark on the training geometry. Its collision rate is only slightly higher than that of GRC-DM, although it reaches 1.50\% under Uniform-High, and its travel time is similar (27.6~s). Because it rarely times out (0.5\%), it completes more episodes successfully than GRC-DM (98.8\% versus 84.5\%). Whether MT-DQN maintains this performance on unseen geometries is not evaluated here, but the effect of its observation is examined in Section~\ref{sec:geometry_robustness}.

Dueling DQL and IER-DQN never time out, but they have the highest collision rates. Dueling DQL crosses in 7.1--8.1~s on average in every scenario, which suggests that it hardly reacts to the traffic. A likely reason is its published reward, which favors a high speed and penalizes collisions only moderately. Its short travel time is also favored by its higher maximum acceleration (5~m/s$^2$ compared with 2.6~m/s$^2$ for GRC-DM). The travel time of IER-DQN is also nearly the same in all scenarios (16.0--16.1~s), which suggests that it rarely adapts to the traffic demand.

The ablation variants show the effect of the two main components on the training geometry. Removing the cross-attention increases the collision rate from 0.33\% to 2.25\% with the Frenet distances and from 0.17\% to 1.38\% without them. At the same time, the timeout rate decreases from 15.2\% to 2.4\% and from 22.0\% to 2.9\%, respectively. The cross-attention thus leads to safer but more cautious policies. Replacing the Frenet distances with Cartesian positions does not increase the collision rate on the training geometry. This is plausible, because on a single fixed geometry, the Cartesian positions and movement intentions implicitly determine the distances along the paths. With cross-attention, however, the Frenet distances reduce the timeout rate from 22.0\% to 15.2\%. Their main benefit becomes apparent when the geometry changes, as shown in Section~\ref{sec:geometry_robustness}.

Overall, GRC-DM achieves a low collision rate under all traffic demands, comparable to that of the rule-based TTC. Its main limitation is the high timeout rate in dense traffic.

\begin{figure*}[!t]
    \centering
    \includegraphics[width=\textwidth]{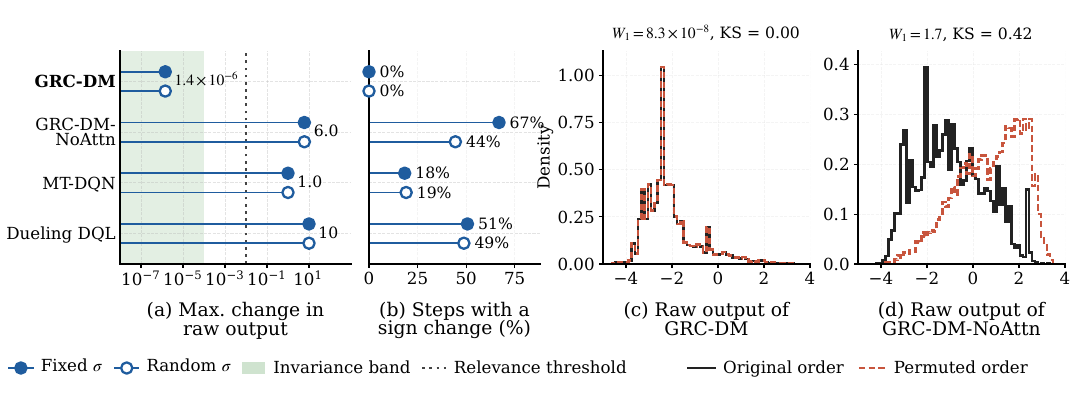}
    \caption{Effect of reordering the neighbors in the state. (a)~Maximum absolute change in the raw policy output (logarithmic scale), with the invariance band (below $10^{-4}$) and the relevance threshold ($10^{-2}$). Output units differ between methods, so magnitudes should not be compared across methods. (b)~Share of steps in which the action changes sign. In (a) and (b), $\sigma$ is either the same for all steps (fixed, filled circles) or drawn anew at each step (random, open circles). (c),~(d)~Distribution of the raw policy output before and after reordering for GRC-DM and GRC-DM-NoAttn. $W_1$ (Wasserstein distance) is the average distance by which the output values shift, and KS (Kolmogorov--Smirnov statistic) is the largest gap between the cumulative distributions, between 0 and 1. Both are zero for identical distributions.}
    \label{fig:order_invariance}
\end{figure*}

\subsection{Robustness to Neighbor Ordering}
\label{sec:permutation_invariance}
To assess whether the learned policies depend on the order of the neighbors in the state, the states of 100 episodes per method are recorded on the orthogonal geometry (Fig.~\ref{fig:intersection_a}) under the Uniform-Medium demand scenario (Table~\ref{tab:eval2}). Only time steps with at least one neighbor are considered. Each recorded state is re-evaluated after reordering all of its neighbor entries, including the zero-padded ones, by a permutation $\sigma$, using either the same $\sigma$ for all steps (fixed) or a new random $\sigma$ at each step (random). For methods with a padding mask, the mask is reordered in the same way. Since the traffic situation remains the same, an order-invariant policy must return the same output. Changes in the raw policy output, that is, before clipping, are treated as numerically zero below $10^{-4}$ (invariance band) and as relevant above $10^{-2}$ (relevance threshold), which corresponds to approximately $0.04$~m/s$^2$ for GRC-DM and GRC-DM-NoAttn. Since the reordering can also place zero-padded entries before valid ones, which does not occur during training, the test shows whether a policy depends on the arrangement of the entries, not how much its behavior would change in normal operation.

GRC-DM is compared with GRC-DM-NoAttn, which differs only in how the neighbor states are processed and thus isolates the effect of the ego-conditioned cross-attention, and with MT-DQN and Dueling DQL in their original form, which process the neighbors as an ordered vector. The NoFrenet variants are omitted because they use the same aggregation as their counterparts. IER-DQN is not included, because it encodes the occupancy of the ego path rather than individual vehicles.

The raw output of GRC-DM changes by at most $1.4 \times 10^{-6}$, well within the invariance band (Fig.~\ref{fig:order_invariance}(a)), and its commanded acceleration never changes sign (Fig.~\ref{fig:order_invariance}(b)). Accordingly, its output distributions before and after reordering coincide up to numerical precision (Fig.~\ref{fig:order_invariance}(c)). This empirically confirms the permutation invariance derived in Section~\ref{sec:ego_conditioned_interaction}.

In contrast, GRC-DM-NoAttn, which lacks the ego-conditioned cross-attention, responds differently to the same traffic situation when only the arrangement of the neighbor entries changes. In this test, its raw output changes by up to 6.0, far above the relevance threshold (Fig.~\ref{fig:order_invariance}(a)), and its commanded acceleration changes sign in 67\% of the steps under the fixed permutation and in 44\% under random permutations (Fig.~\ref{fig:order_invariance}(b)). Moreover, its output distribution shifts toward higher values (Fig.~\ref{fig:order_invariance}(d)), so that the policy brakes less and accelerates more although the traffic is unchanged. Dueling DQL and MT-DQN, which also process the neighbors as an ordered vector, show the same dependence, with sign changes in approximately 50\% and 18--19\% of the steps, respectively (Fig.~\ref{fig:order_invariance}(b)).

Changes in the neighbor order can also occur during normal driving. Two vehicles at similar distances from their conflict points can swap places in the state between consecutive steps, so an order-dependent policy may change its action although the traffic situation has hardly changed. GRC-DM avoids this problem by design. Since it differs from GRC-DM-NoAttn only in how the neighbor states are processed, its order invariance can be attributed to the ego-conditioned cross-attention.

These results also put the lower timeout rate of GRC-DM-NoAttn on the training geometry into perspective (Section~\ref{sec:safety_efficiency}). Its decisions depend partly on the arrangement of the neighbor entries and not only on the traffic situation, and its collision rate is higher than that of GRC-DM (2.25\% versus 0.33\%). Its fewer timeouts should therefore not be interpreted as better decision-making. In the original order, the raw output of GRC-DM is concentrated at lower values than that of GRC-DM-NoAttn (Fig.~\ref{fig:order_invariance}(c) and~(d)), which is consistent with its more cautious behavior.

\begin{figure*}[!t]
    \centering
    \includegraphics[width=\textwidth]{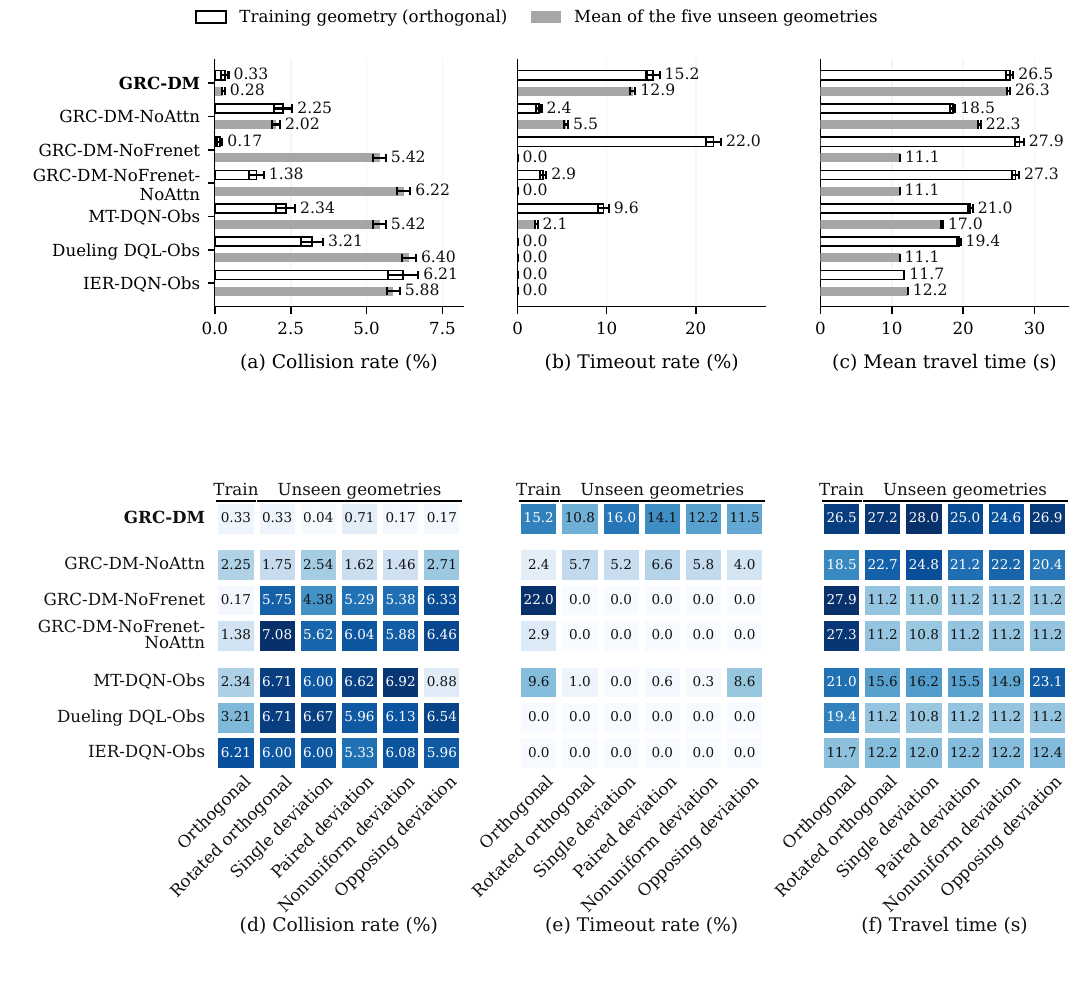}
    \caption{Generalization to unseen intersection geometries. All methods are trained only on the orthogonal geometry. Top: (a)~collision rate, (b)~timeout rate, and (c)~mean travel time on the training geometry (white bars) and averaged over the five unseen geometries (filled bars), with error bars showing $\pm$ one standard error. Bottom: (d)~collision rate, (e)~timeout rate, and (f)~mean travel time on each unseen geometry in Figs.~\ref{fig:intersection_b}--\ref{fig:intersection_f}. In (d)--(f), darker cells indicate higher values, and each panel has its own color scale.}
    \label{fig:geometry_overview}
\end{figure*}

\subsection{Generalization to Unseen Intersection Geometries}
\label{sec:geometry_robustness}
This test examines whether the learned policies remain safe on intersection geometries that were not seen during training. All methods are trained only on the orthogonal geometry (Fig.~\ref{fig:intersection_a}) and are then evaluated, without retraining, on the five geometries in Figs.~\ref{fig:intersection_b}--\ref{fig:intersection_f}. The learning-based benchmarks are represented by their ``-Obs'' versions (Section~\ref{sec:agent_variants}). These share the learning algorithm, reward, and action space of GRC-DM, so differences in generalization can be attributed to the state representation. How the complete published methods perform on the unseen geometries is not evaluated here. The results are shown in Fig.~\ref{fig:geometry_overview}.

GRC-DM achieves the lowest collision rate of all policies in this test on every unseen geometry. Its collision rate lies between 0.04\% and 0.71\%, with a mean of 0.28\%, compared with 0.33\% on the training geometry. Its timeout rate (10.8--16.0\%, compared with 15.2\%) and travel time (24.6--28.0~s, compared with 26.5~s) also remain in a similar range. The learned behavior is therefore largely preserved on the unseen geometries.

The ablation variants show that this generalization results mainly from the Frenet distances. On the training geometry, GRC-DM-NoFrenet has the lowest collision rate of all methods (0.17\%), but on the unseen geometries, its collision rate rises to 4.38--6.33\%. At the same time, its timeout rate drops from 22.0\% to zero and its travel time from 27.9~s to approximately 11~s, which suggests that the policy rarely yields to other vehicles anymore. Rotating the intersection is already sufficient to cause this loss (5.75\%). In contrast, GRC-DM-NoAttn retains the Frenet distances, and its collision rate on the unseen geometries (1.46--2.71\%) remains close to that on the training geometry (2.25\%). The cross-attention further improves safety when it is combined with the Frenet distances, reducing the mean collision rate on the unseen geometries from 2.02\% to 0.28\%. Without the Frenet distances, however, it does not prevent the loss of performance.

The benchmarks confirm the importance of the state representation. With the Cartesian observations of MT-DQN-Obs and Dueling DQL-Obs, the mean collision rate rises from 2.34\% and 3.21\% on the training geometry to 5.42\% and 6.40\% on the unseen geometries, respectively. The only exception is MT-DQN-Obs on the opposing deviation (0.88\%), where its timeout rate and travel time also remain close to those on the training geometry. IER-DQN was designed to generalize across intersection layouts, and the collision rate of IER-DQN-Obs indeed changes little between the training geometry (6.21\%) and the unseen geometries (5.88\% on average). However, it is high on all geometries, and the short travel times of approximately 12~s and the absence of timeouts suggest that the policy rarely yields. Its results therefore do not show whether its observation supports the transfer of safe behavior, and the conclusions of this section do not rely on them.

The low collision rate of GRC-DM comes at the cost of efficiency. Because of its timeouts, GRC-DM completes 83.9--88.9\% of the episodes on the unseen geometries successfully, which is the lowest success rate among the compared policies. It also has the longest mean travel time (26.3~s, compared with 11.1--22.3~s for the other policies). However, fewer timeouts and shorter travel times do not indicate better decisions here, since every policy without timeouts on an unseen geometry collides in more than 4\% of the episodes. GRC-DM thus preserves safety on the unseen geometries by waiting longer when necessary.

\begin{figure*}
    \centering
    \includegraphics[width=0.70\linewidth]{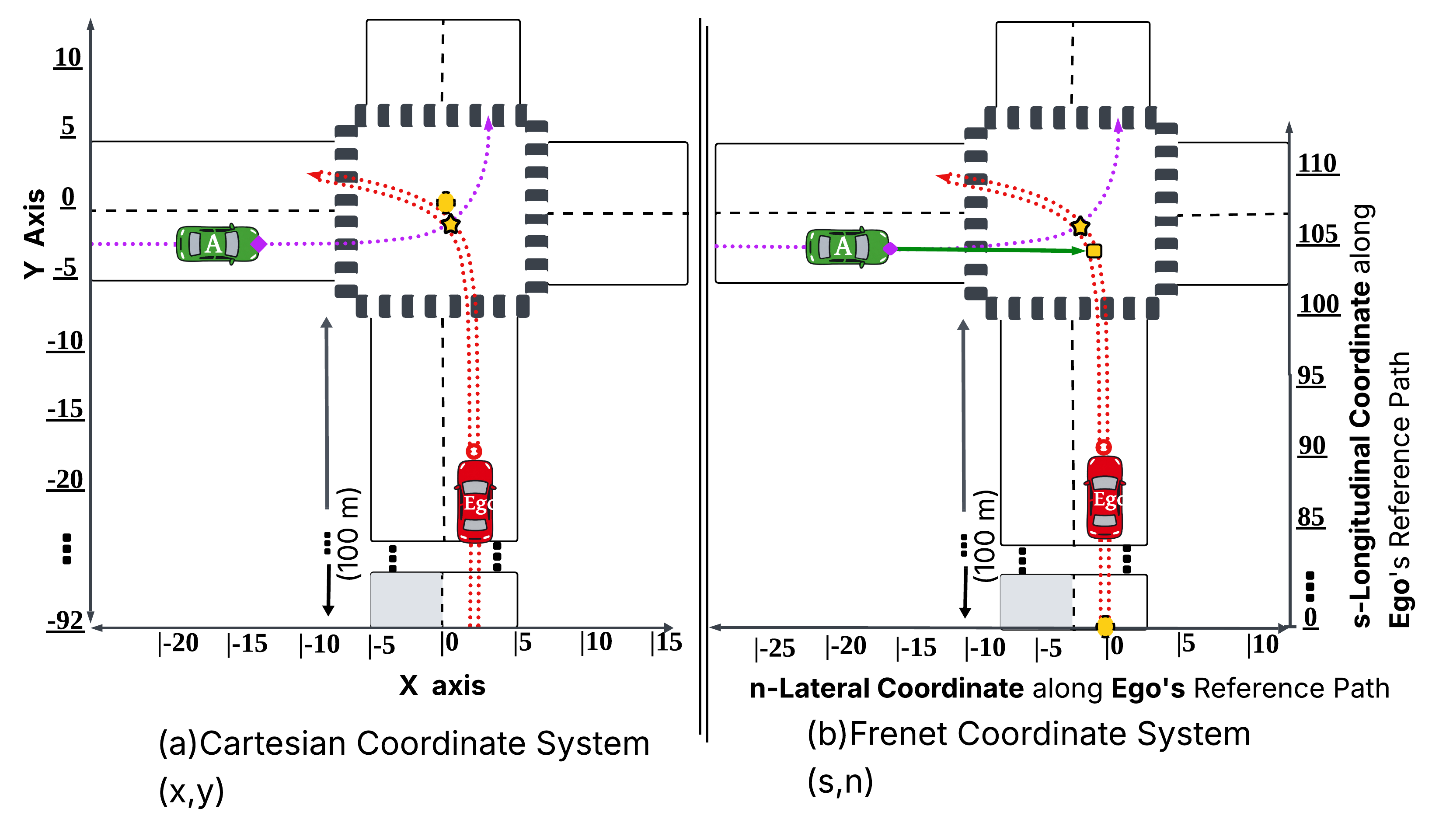}
    \caption{Cartesian-to-Frenet coordinate transformation for an intersection scenario. (a) Global Cartesian coordinates $(x,y)$ of the ego vehicle (red unfilled circle) and vehicle $A$ (purple diamond) on their reference paths. (b) Frenet coordinates $(s,n)$ defined along the ego vehicle's reference path. The yellow circle marks the origin, the yellow star the shared conflict point, and the yellow rectangle the projection of vehicle $A$'s front-bumper center onto the ego vehicle's reference path.}
    \label{fig:frenet_coordinate_system}
\end{figure*}

\section{Conclusion and Limitations}
\label{sec:conclusion}
This paper presented GRC-DM, a single-agent DRL framework for decision-making at unsignalized intersections. Its central idea is to design the state so that the learned policy can generalize to unseen intersection geometries without having to learn the geometry explicitly. To this end, the state describes how the vehicles relate to their shared conflict points rather than where they are located. The proposed three-stage state representation encodes each potential conflict with the ego vehicle by Frenet distances, velocities, and movement intentions, selects the most relevant neighbors, and aggregates them through ego-conditioned cross-attention into a state that is invariant to their ordering.

The results confirm the benefit of this representation. Trained only on an orthogonal intersection, GRC-DM achieved the lowest collision rate of all compared policies on each of the five unseen geometries, with a mean of 0.28\% compared with 0.33\% on the training geometry. When the Frenet distances were replaced with Cartesian positions, the collision rate rose from 0.17\% on the training geometry to 5.42\% on the unseen geometries, which shows that the generalization results mainly from the Frenet distances. The cross-attention further reduced the mean collision rate on the unseen geometries from 2.02\% to 0.28\%, and reordering the neighbors left the decisions of GRC-DM unchanged. These findings indicate that, within the evaluated class of intersections, generalization can be achieved through the design of the state representation, without training on multiple geometries.

Two limitations should be considered. First, GRC-DM trades efficiency for safety. It exceeded the time limit in 15.2\% of the episodes on the training geometry, mainly in dense traffic, and in 12.9\% on the unseen geometries, where it also had the longest mean travel time of all compared policies (26.3~s). This cautious behavior is likely favored by the background vehicles, which never yield to the ego vehicle, and by a reward that does not penalize waiting explicitly. Second, the evaluation is limited to simulated single-lane four-way intersections in which all vehicles are CAVs with ideal communication.

Future work will first address the timeouts and the longer travel times of GRC-DM to develop more efficient decision-making strategies without compromising safety. In addition, the evaluation will be extended to intersection configurations that were not considered in this study, such as multi-lane, T-shaped, and other road topologies. Another natural next step is to investigate GRC-DM under more realistic sources of uncertainty, including perception errors, transient communication outages, and uncertain maneuver intentions of the surrounding vehicles, as well as in mixed traffic with human-driven vehicles that do not share their states.

\section*{Acknowledgment}
The authors thank Prof. Elisabeth Uhlemann, M\"alardalen University, for her detailed review of this paper and for her valuable comments. 

\appendices
\section{Preliminaries: Frenet Coordinate System}
\label{app:preliminaries_frenet_space}

A global Cartesian coordinate system describes a position by a pair $(x,y)$ relative to a fixed frame. The Frenet coordinate system instead describes a position relative to a reference path: the longitudinal coordinate $s$ is the arc length traveled along the path, and the lateral coordinate $n$ is the signed perpendicular offset from it. Cartesian coordinates thus indicate where a point lies in the plane, whereas Frenet coordinates indicate how far along the path it is and to which side it deviates. A point on the path satisfies $n=0$ and is characterized by $s$ alone.

Fig.~\ref{fig:frenet_coordinate_system} illustrates the transformation. In Cartesian coordinates (Fig.~\ref{fig:frenet_coordinate_system}(a)), the front-bumper centers of the ego vehicle and vehicle $A$ are located at $(2.5,-18)$ and $(-13,-2.5)$, respectively, and their reference paths intersect at the conflict point $(1,-1)$. In Frenet coordinates along the ego vehicle's reference path (Fig.~\ref{fig:frenet_coordinate_system}(b)), whose start defines the origin $(s,n)=(0,0)$, the ego vehicle lies at $(90,0)$ and the conflict point at $(106,0)$, giving a longitudinal Frenet distance of $\Delta s^{ego}_{cp,A}=106-90=16$~m. Vehicle $A$ does not lie on this path; its perpendicular projection lies at $s=104$, and its lateral offset is $n=-15$, indicating a position $15$~m to the left of the path.

Formally, let $\Gamma:[0,L]\rightarrow\mathbb{R}^2$ denote the centerline of a reference path of length $L$, parameterized by arc length $s$. At each point $\Gamma(s)$, the unit tangent and unit normal vectors are
\begin{equation}
\mathbf{T}(s) = \frac{\mathrm{d}\Gamma}{\mathrm{d}s}(s),
\qquad
\mathbf{N}(s) = \mathbf{R}\!\left(-\tfrac{\pi}{2}\right)\mathbf{T}(s),
\end{equation}
where $\mathbf{R}(-\pi/2)$ denotes a clockwise rotation by $90^\circ$, so that $\mathbf{N}(s)$ points to the right of the direction of travel. For a point $\mathbf{p}\in\mathbb{R}^2$, the longitudinal coordinate is the arc length of the closest point on the path,
\begin{equation}
s^{*} = \arg\min_{s\in[0,L]} \left\| \mathbf{p}-\Gamma(s) \right\|,
\end{equation}
and the lateral coordinate $n$ is the signed offset along $\mathbf{N}(s^{*})$, such that
\begin{equation}
\mathbf{p} = \Gamma(s^{*}) + n\,\mathbf{N}(s^{*}),
\end{equation}
with $n>0$ to the right and $n<0$ to the left of the path. The pair $(s^{*},n)$ thus describes $\mathbf{p}$ entirely relative to the reference path.

\bibliographystyle{IEEEtran}
\bibliography{refs}

\end{document}